\documentclass[review]{elsarticle}
\usepackage{setspace}
\usepackage{array}
\usepackage{amsfonts}
\usepackage{mathtools}
\usepackage{lineno,hyperref}
\usepackage{graphicx}
\usepackage{subfigure}
\usepackage{multirow}
\usepackage{amsmath}
\usepackage{amssymb}
\usepackage{color}
\usepackage{xcolor}
\usepackage{colortbl, booktabs}
\usepackage{colortbl}
\usepackage{natbib}
\usepackage{booktabs}
\usepackage{algorithm}
\usepackage{algpseudocode}
\DeclareGraphicsExtensions{.pdf}
\modulolinenumbers[1]

\algrenewcommand\algorithmicrequire{\textbf{In:}}
\algrenewcommand\algorithmicensure{\textbf{Out:}}

\journal{Pattern Recognition}

\begin{document}

\begin{frontmatter}

\title{MCSP: Incorporating Multi-view Coherence and Shape Priors in Diffusion Models for Tooth Generation}

\author[1,2]{Yan Tian\corref{cor1}}
\ead{tianyan@zjgsu.edu.cn}

\author[1]{Qiutao Song}

\author[4]{Zhaocheng Xu}

\author[5,6]{Weiping Ding}

\author[7,8]{Mahmoud Hassaballah}

\author[9]{Karen Egiazarian}

\author[10]{Aura Conci}

\author[11]{Abdulkadir Sengur}

\author[12,13]{Leszek Rutkowski}

\address[1]{School of Computer Science and Technology, Zhejiang Gongshang University, Hangzhou, China}

\address[2]{Zhejiang Key Laboratory of Big Data and Future E-Commerce Technology, Hangzhou, China}

\address[4]{School of Mathematical and Computational Sciences, Massey University, Auckland, New Zealand}

\address[5]{School of Artificial Intelligence and Computer Science, Nantong University, Nantong, China}

\address[6]{Faculty of data science, City University of Macau, Macau, China}

\address[7]{Department of Computer Science, College of Computer Engineering and Sciences, Prince Sattam Bin Abdulaziz University, AlKharj, Saudi Arabia}

\address[8]{Department of Computer Science, South Valley University, Qena, Egypt}

\address[9]{Department of Computing Sciences, Tampere University, Tampere, Finland.}

\address[10]{Department of Computer Science, Universidade Federal Fluminense, Niteroi, Brazil.}

\address[11]{Department of Electrical and Electronic Engineering, Faculty of Technology, Firat University, Elazig, Turkey.}

\address[12]{Systems Research Institute of the Polish Academy of Sciences, Warsaw, Poland}

\address[13]{AGH University of Krakow, Krakow, Poland}

\cortext[cor1]{Corresponding authors: Yan Tian}

\begin{abstract}
The generation of a missing tooth plays an important role in medical treatment and pattern recognition.
However, diffusion models in multiview editing depend on score distillation sampling (SDS) to enforce 3D awareness, which cannot model the joint image distribution of multiple views.
In addition, the collision avoidance term in neural radiance field (NeRF) fine-tuning often yields odd results due to the lack of shape prior for human teeth.
In this paper, we propose MCSP incorporating Multiview Coherence and Shape Priors, where a multiview score distillation function (MSDS) is formulated during the multiview editing stage by incorporating a compatibility function that encodes inter-view coherence, which is based on image-to-image translation and reconstruction loss.
Moreover, the defective tooth is renovated by adding shape priors distilled by a diffusion model and encouraging the consistency between this tooth prior and the generated tooth to avoid collision conflict.
The experimental results on two tooth generation datasets indicate that our approach improves the multiview consistency and realism of the generated teeth by a margin compared to the prevailing approaches.
Project page: \href{https://songqt3.github.io/CrownDesign/}{https://songqt3.github.io/CrownDesign/}.
\end{abstract}

\begin{keyword}
\texttt{Diffusion Model} \sep \texttt{Neural Radiance Field} \sep \texttt{3D Generation} \sep  \texttt{Dental Design} \sep  \texttt{Dental Digitization}
\end{keyword}

\end{frontmatter}


\section{Introduction}
The generation of a dental model is to restore its shape or aesthetic appearance of missing teeth plays an important role in medical treatment and pattern recognition. 
Missing-tooth restoration differs fundamentally from generic scene editing because the generated geometry must satisfy both anatomical morphology and patient-specific spatial constraints imposed by adjacent teeth and surrounding oral tissues. 
Previous dental restoration and crown-generation studies~\cite{tian2022dual,ding2023morphology,wang2025diff,tian2026DM-CFO} have investigated data-driven or geometry-aware strategies for reconstructing anatomically plausible tooth surfaces from the surrounding dentition. 
Nevertheless, directly incorporating priors into diffusion-guided multiview 3D editing remains insufficiently explored. 

Recent approaches have introduced diffusion priors into neural radiance field (NeRF)-based 3D editing through several distinct strategies. 
Iterative dataset-update methods progressively propagate 2D edits into a 3D representation~\cite{haque2023instruct,weber2024nerfiller}, whereas other approaches improve cross-view consistency through feature or latent interaction~\cite{shahbazi2024inserf,patashnik2024consolidating,karim2023free}, geometric guidance~\cite{mirzaei2023spin,rojas2024datenerf,chen2024mvip}, or view-aware reprojection and inpainting~\cite{mirzaei2023spin,rojas2024datenerf,dong2024vica}. 
Despite their different designs, these approaches share the challenge of transferring stochastic 2D diffusion priors into a coherent 3D representation. 
However, the ability of the score distillation sampling (SDS) to model the joint image distribution of multiple views is limited, leading to a drawback in 3D consistency. 
Furthermore, the designed tooth model is strictly restricted by its adjacent teeth and oral tissues, and any violation seriously affects the function or aesthetics of the generated tooth model.
However, the collision avoidance term often yields odd results as a result of the lack of shape prior for human teeth.

Inspired by energy-based distribution modeling~\cite{tian2020joint}, which is used to evaluate the consistency between different distributions, the SDS can be extended by jointly learning the multiview image distribution.
In addition, since teeth within the same category have small intravariance, a shape prior can be learned for each tooth category to recover characteristics of the tooth surface while encouraging the generated tooth to comply with this shape prior.

\begin{figure}[htbp]
\centering
\subfigure[Iterative dataset update]{\includegraphics[width=0.49\linewidth]{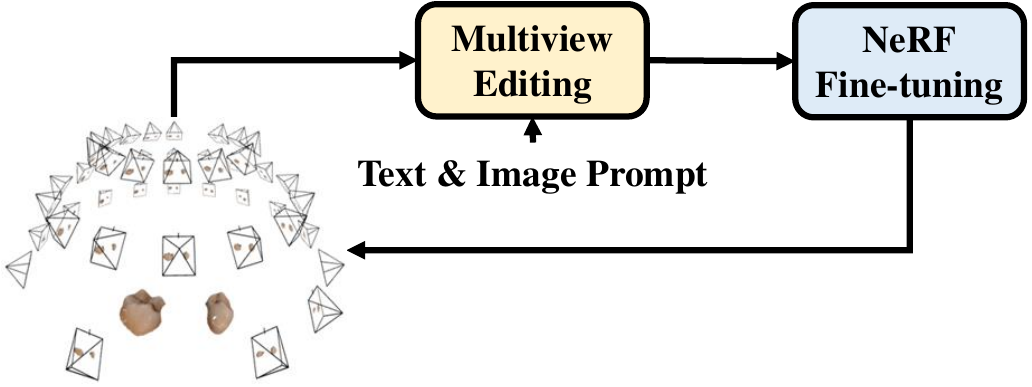}}
\subfigure[Our approach]{\includegraphics[width=0.49\linewidth]{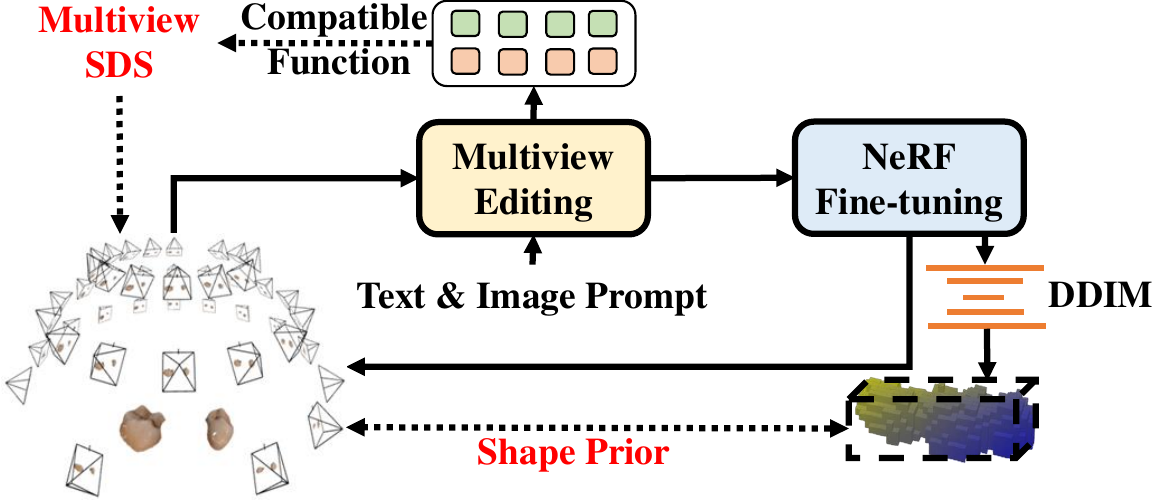}}
\caption{\textbf{Illustration of the comparison between the iterative dataset update and the proposed approach.} 
(a) Iterative dataset update alternates multiview image editing and NeRF fine-tuning. 
(b) Our approach extends the SDS to optimize the multiview image distribution and incorporates a shape prior to avoid shape distortion.
The dotted lines refer to the optimization of the distribution of multiview and shape priors.
}\label{figchallenges}
\end{figure}

We follow the infrastructure of iterative dataset update (IDU)~\cite{haque2023instruct}, which is illustrated in Fig.~\ref{figchallenges}(a), alternating updating of images of a target tooth using a revised diffusion model and consolidating 3D representation by fine-tuning the NeRF~\cite{mildenhall2021nerf}.
The contributions of the proposed Multiview Coherence and Shape Priors  (MCSP) are illustrated in Fig.~\ref{figchallenges}(b).
In multiview editing, the relationship between the image distributions of multiple views is explicitly learned by designing a compatible
function, and then a multiview score distillation function (MSDS) is derived by integrating this inter-view-coherence compatibility function.
A diffusion-based occupancy model is trained using the standard noise-prediction objective, and denoising diffusion implicit model (DDIM)~\cite{ho2020denoising} sampling is employed during inference to obtain the denoised shape prior.
In NeRF fine-tuning, the defective tooth can be renovated by adding this shape prior to restore the function and aesthetics of the generated tooth model.

The main contributions of this paper are listed below.
\begin{itemize}
\item A novel framework is proposed to automatically generate missing teeth with 3D consistency and while effectively mitigating collision conflicts by iterating the multiview editing and NeRF fine-tuning processes.
\item The score distillation function is extended to optimize the distribution of multiview images by designing a compatibility function to explore the relationship between the image distributions of multiple views.
\item The knowledge of tooth shape is explicitly learned in the occupancy space by using a denoising diffusion implicit model, and the shape prior loss is introduced to enhance consistency between the tooth prior and the generated tooth. 
\end{itemize}

The subsequent sections of this paper are structured as follows. 
Section~\ref{relatedWork} provides a review of studies on 3D diffusion models and multiview diffusion models.
Section~\ref{ourApproach} introduces the proposed approach. 
Section~\ref{results} provides the experimental results. 
Conclusion remarks are presented in Section~\ref{conclusion}.

\section{Related Work}    \label{relatedWork}
In this section, we provide a brief review of the literature on dental restoration and tooth generation, diffusion-Based 3D generation and editing, and multiview diffusion and NeRF editing.

\subsection{Dental Restoration and Tooth Generation}
Automatic dental restoration recovers the morphology of a missing or defective tooth while satisfying both anatomical and functional constraints imposed by the surrounding dentition~\cite{mumtaz2023llms}. 
Tian et al.~\cite{tian2022dual} proposed a dual-discriminator adversarial learning framework for dental occlusal surface reconstruction, in which adversarial supervision was employed to improve the realism of reconstructed occlusal morphology. 
Ding et al.~\cite{ding2023morphology} subsequently investigated 3D-DCGAN for dental crown design and evaluated both crown morphology and mechanical performance. 
These GAN-based methods directly learn dental geometry from domain-specific training data, but their generation mechanisms differ fundamentally from multiview image-guided 3D editing.

More recently, diffusion models have been introduced into dental geometry generation. 
Diff-OSGN~\cite{wang2025diff} formulates occlusal surface generation as a diffusion process and incorporates geometric constraints to improve the anatomical plausibility of the generated surface. 
DM-CFO~\cite{tian2026DM-CFO} further considers compositional 3D tooth generation and introduces collision-free optimization to explicitly account for spatial interactions among dental components. 
These studies demonstrate that dental morphology and collision constraints are essential priors for clinically meaningful tooth generation.

\subsection{Diffusion-Based 3D Generation and Editing}
Recently, diffusion models~\cite{ho2020denoising} have become the main architecture in image editing. 
It comprises two processes: the forward process, which progressively adds noise to the image until it becomes Gaussian noise, and the reverse process, which progressively reduces the noise to reconstruct the original image.

On the other hand, 3D diffusion-based models~\cite{xue2026SVGS} have been introduced in 3D generation, adding and removing noise directly from 3D representations during diffusion and sampling processes. 
Although 3D generative diffusion models have developed rapidly, resource consumption in 3D representation is prohibited, where tens of minutes are spent per asset to attain satisfactory editing results. 

Very recently, structured and part-aware 3D generation has attracted considerable attention.
TRELLIS~\cite{xiang2025structured} introduces a structured latent representation that disentangles geometry, appearance, and local detail within a unified 3D latent space. 
However, it requires a large-scale curated 3D asset library for training the structured latent. 
From One to More~\cite{dong2025one} proposes contextual part latents for 3D generation, where a single reference part is progressively expanded into a complete multi-part object. 
FullPart~\cite{ding2026fullpart} further advances part-based generation by producing each 3D part at full resolution.
While these part-aware strategies are effective for general-purpose objects composed of semantically distinct components, human teeth of the same category exhibit very small intra-class shape variance and are tightly constrained by the surrounding oral anatomy.

\subsection{Multiview Diffusion and NeRF Editing}
When limited 3D scene data are available, different strategies should be considered to enhance 3D representations by extracting prior information from 2D diffusion models.
Multiview diffusion models~\cite{poole2022dreamfusion} utilize image-conditioned diffusion models. However, it is difficult for a 2D model to simultaneously produce consistent multiview editing outcomes in terms of geometry, lighting, and textures. 
To address this issue, the IDU~\cite{haque2023instruct,weber2024nerfiller} alternately edits a randomly chosen view and then optimizes 3D scenes using the modified image. 

In the 2D editing stage, image ensembles~\cite{weber2024nerfiller}, 3D-aware attention~\cite{shahbazi2024inserf,patashnik2024consolidating}, and an editing transformer~\cite{karim2023free,tian2024rgb} are often employed to interact and align latents from different viewpoints, while CSD-Edit~\cite{kim2023collaborative} explores the image relation of different views by using a kernel function on Stein variational gradient descent (SVGD). 
Multiview depth~\cite{mirzaei2023spin,rojas2024datenerf} or normal images~\cite{chen2024mvip} are also rendered by the reconstructed NeRF and independently edited by geometry diffusion prior to ensure high-quality geometry editing.
Some methods~\cite{dong2024vica,mirzaei2023spin} combine visual information from other views to generate an inpainted image of a targeted view by using these reprojected images as constraints of a diffusion model.
To handle artifacts caused by large viewpoint differences, a hybrid inpainting~\cite{rojas2024datenerf} that uses depth cues from different viewpoints in different denoising steps was designed to preserve flexibility to fix reprojection artifacts.
ViCA-NeRF~\cite{dong2024vica} also employs a blending diffusion model to align latent codes between edited and unedited images.
However, these methods mainly rely on the SDS to enforce 3D awareness. However, the SDS cannot model the joint image distribution of multiple views, leading to a drawback in 3D consistency.

Beyond the multiview editing strategies discussed above, several concurrent efforts have advanced generative NeRF from complementary perspectives. 
ID-NeRF~\cite{li2025id} directly introduces generative priors into neural rendering, distilling knowledge from a pretrained diffusion model into an intermediate latent space and uses the resulting prior to refine reprojected features.
The work~\cite{wang2025learning} models hierarchical uncertainty over hybrid neural representations to guide next-best-view selection and improve reconstruction quality, while IE-NeRF~\cite{wang2025ie} jointly estimates transient masks and exploits image inpainting to reduce the influence of transient occlusions in unconstrained image collections.
However, they primarily address reconstruction or novel-view synthesis rather than anatomically constrained 3D editing, and they do not explicitly optimize the joint distribution of edited multiview images together with a category-specific collision-aware shape prior.

Recently, several advanced methods have been proposed to enhance multiview consistency and editing capabilities. 
For instance, MVEdit~\cite{chen2024generic} and VcEdit~\cite{wang2024view} leverage cross-view attention mechanisms and view-consistent constraints to align features across different viewpoints, significantly reducing multi-view inconsistencies. 
CMD~\cite{li2025cmd} and CSD-Edit~\cite{kim2023collaborative} explore the joint distribution of multi-view images by coupling the denoising processes across views. 
On the other hand, Instant3dit~\cite{barda2025instant3dit} focuses on fast, instruction-guided 3D editing primarily based on explicit mesh representations. 
While these methods achieve remarkable success in general 3D scene editing, applying them directly to dental model generation remains challenging. 
The strict anatomical constraints and the need for collision avoidance with adjacent teeth require implicit representations and domain-specific shape priors.

\section{The Proposed Approach}  \label{ourApproach}
\begin{figure*}[htbp]
\centering
\includegraphics[width=0.9\linewidth]{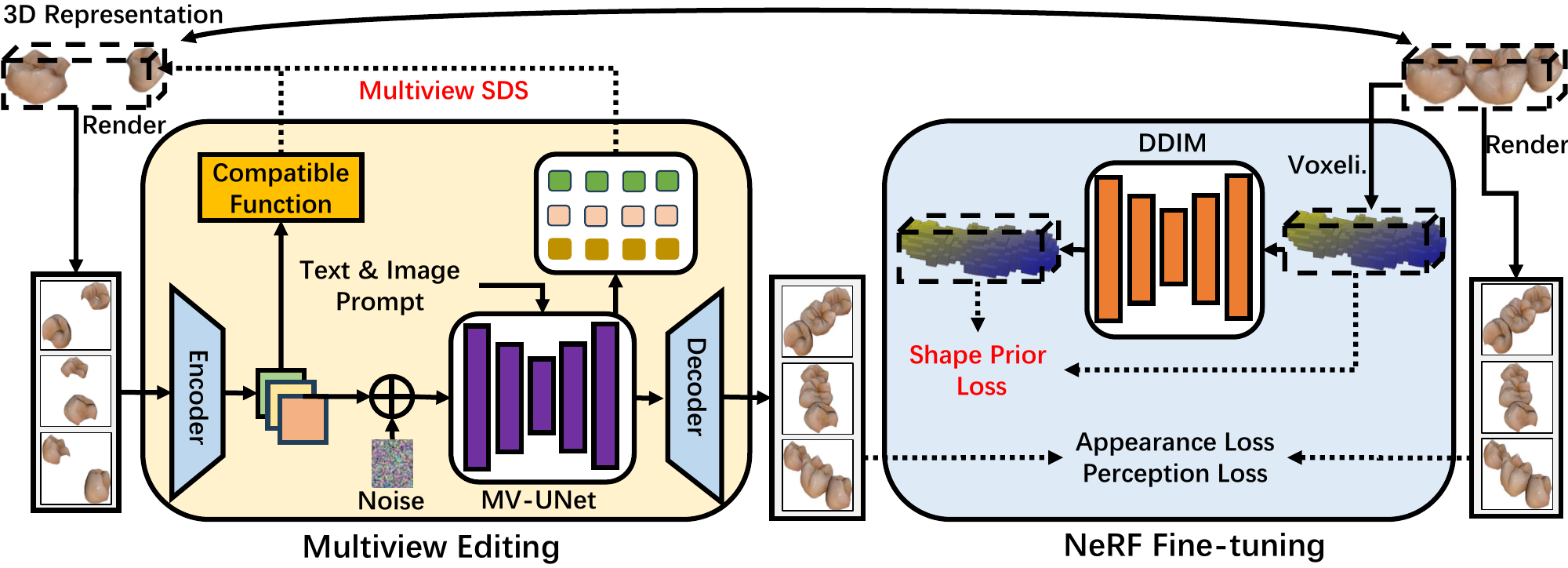} \\
\caption{\textbf{An illustration of the proposed approach.}
Given an original NeRF, a VAE encoder maps rendered multiview images into the latent space, where a diffusion model generates consistent results by employing MSDS. 
Then, the NeRF is updated by simulated images, where the shape prior is explored to maintain the characteristics of the tooth shape.
The frozen VAE decoder maps denoised latents back to pixel space for NeRF supervision.
The dotted lines indicate optimization/loss terms rather than forward data flow.
}\label{figFramework}
\end{figure*}

Given a reconstructed NeRF in an oral scenario, instruction text, and reference image describing editing, the proposed approach generates an edited NeRF in an IDU architecture. 
Details of our approach are illustrated in Fig.~\ref{figFramework}.

\subsection{Primitive: Iterative Dataset Update}  \label{IDU}
The IDU alternates updating images at captured viewpoints with the help of a diffusion model and subsequently consolidates these edits into the globally consistent 3D representation through standard NeRF training.

\textbf{Multiview Image Editing by Score Distillation Sampling}.
Assume that NeRF is represented by parameters $\mathbf{\theta}_i$ with the iteration step $i$.
Rendered RGB images $\mathbf{x}^v_i$ are obtained by a rendering function $g(\theta_i, \mathbf{c}^v_i)$, where $\mathbf{c}^v_i$ are the camera poses with view index $v$ in iteration $i$. 
These rendered images $\mathbf{x}^v_i$ are mapped into the latent space of a pre-trained latent diffusion model by the frozen variational autoencoder (VAE) encoder $\mathcal{E}(.)$, yielding latents $\mathbf{z}^v_i = \mathcal{E}(\mathbf{x}^v_i)$. 
The noised latents $\mathbf{z}^v_{i,t}$ are generated via a linear combination of original latents $\mathbf{z}^v_{i,0} = \mathbf{z}^v_i$ and added noises $\varepsilon_i$ weighted by variance
schedule.
A pre-trained 2D diffusion model with parameters $\Phi$ (also frozen) yields predicted noises $\varepsilon_{\Phi}(\mathbf{z}^v_{i,t}, t, \mathbf{m}_I, \mathbf{m}_T)$ to fit real noises $\varepsilon_i$ added to generate noisy latents $\mathbf{z}^v_{i,t}$ by using a conditioning image prompt $\mathbf{m}_I$, a text prompt $\mathbf{m}_T$, and a timestep $t$.
In score distillation sampling, the KL-divergence is used to minimize the discrepancy between the image distribution $p_t(\mathbf{z}^v_{i,t} | \mathbf{c}^v_i, \mathbf{m}_I, \mathbf{m}_T)$ from the denoising process and the rendering distribution $q^{\theta_i}_t(\mathbf{z}^v_{i,t} | \mathbf{c}^v_i, \mathbf{m}_I, \mathbf{m}_T)$ from the diffusion process
\begin{equation} \label{eq1}
   \min_{\theta_i} D_{KL}(q^{\theta_i}_t(\mathbf{z}^v_{i,t} | \mathbf{c}^v_i, \mathbf{m}_I, \mathbf{m}_T) || p_t(\mathbf{z}^v_{i,t} | \mathbf{c}^v_i, \mathbf{m}_I, \mathbf{m}_T)),
\end{equation}
and this equation is solved by the score distillation function as follows:
\begin{equation} \label{eq2}
\bigtriangledown_{\theta_i} L_{SDS}(\theta_i) = 
\mathbb{E}_{\varepsilon_{\Phi}, t} [\omega(i,t) ( \hat{\varepsilon}_{\Phi}(\mathbf{z}^v_{i,t}, t, \mathbf{m}_I, \mathbf{m}_T) - \varepsilon_i) \frac{\partial g(\theta_i, \mathbf{c}^v_i)}{\partial \theta_i}],
\end{equation}
where $\omega(i,t)$ is the SDS weighting function.
The predicted noises $\hat{\varepsilon}_{\Phi}(\mathbf{z}^v_{i,t}, t, \mathbf{m}_I, \\ \mathbf{m}_T) = (1+s) \varepsilon_{\Phi}(\mathbf{z}^v_{i,t}, t, \mathbf{m}_I, \mathbf{m}_T) - s \varepsilon_{\Phi}(\mathbf{z}^v_{i,t}, t, \varnothing, \varnothing)$ is modification of predicted noise with classifier-free guidance (CFG) weight $s$, and can be used to derive the predicted latents:
\begin{equation} \label{eq3}
\hat{\mathbf{z}}^v_{i,0} = \frac{\mathbf{z}^v_{i,t} - \sqrt{1-\bar{\alpha}_t}\hat{\varepsilon}_{\Phi}(\mathbf{z}^v_{i,t}, t, \mathbf{m}_I, \mathbf{m}_T)}{\sqrt{\bar{\alpha}_t}}, 
\end{equation}
where $\bar{\alpha}_t$ is a variance schedule to control the Gaussian noise component.
The edited image $\hat{x}^v_{i,0}$ is obtained by the frozen VAE decoder $\mathcal{D}(.)$, i.e., $\hat{x}^v_{i,0} = \mathcal{D}(\hat{\mathbf{z}}^v_{i,0})$.

\textbf{NeRF Fine-tuning and Iteration Process}.
NeRF is updated in an alternating cycle where images, generated by NeRF, are modified by a diffusion model and then used as supervision for NeRF fine-tuning.

The image dataset used at the start of optimization consists of an initial set of photos captured from various angles.
Edited photos may be inconsistent because these images are cached independently and act as conditioning inputs for the diffusion model at each stage.
However, as images are repeatedly employed to update NeRF and are continuously rerendered and enhanced, they gradually converge to provide a globally consistent representation of the modified scene.
At the iteration step $i$, after $d$ images are edited by the diffusion model, $n$ images are selected to update the NeRF, where $d$ denotes the number of edited views in the current editing round and $n$ denotes the number of views sampled for NeRF fine-tuning.
NeRF is updated by optimizing appearance loss:
\begin{equation} \label{eq4}
L_{app}=\sum_{r \in R}\left\|\hat{C}(r)-C_{gt}(r)\right\|_{2}^{2},
\end{equation}
where ${C_{gt}(r)}$ is the ground truth color of the pixel associated with the ray ${r}$, ${\hat{C}(r)}$ is the predicted color, and ${R}$ denotes the set of camera rays for the image.

\subsection{Multiview Score Distillation Sampling}
\begin{figure}[htbp]
\centering
\includegraphics[width=0.6\linewidth]{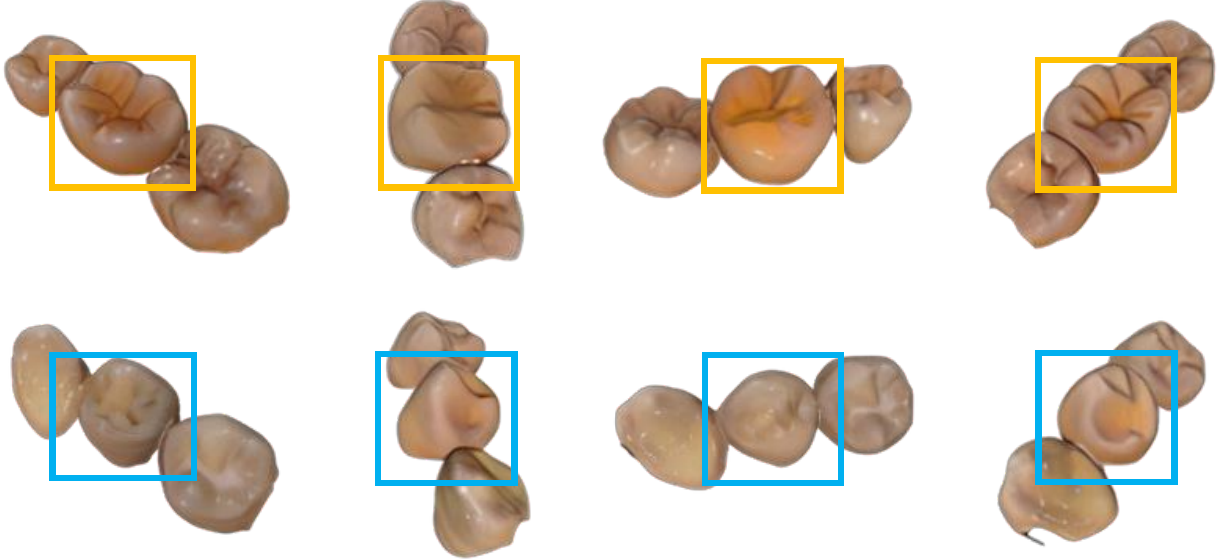} \\
\caption{\textbf{Illustration of the drawbacks in score distillation sampling.}
Each row represents a sample. 
The orange and blue squares highlight the generated teeth.
The 2D diffusion model generates inconsistent, view-agnostic images of molars and premolars.
}\label{figSDS}
\end{figure}

Although SDS minimizes KL-divergence between the image distribution from the denoising process and the rendering distribution from the diffusion process for each view, it is unable to accurately model the joint image distribution of multiple views, leading to inconsistency between different views.
Examples are illustrated in Fig.~\ref{figSDS}.
The 2D diffusion model generates inconsistent and view-agnostic pictures of a molar and a premolar.

Inspired by energy-based distribution modeling~\cite{tian2020joint}, which can be employed to assess the consistency between different distributions, we opted to extend SDS by jointly learning the multiview image distribution simultaneously.
Specifically, the relation between image distributions of multiple views is explicitly learned by designing a compatibility function that assembles the discrepancy between a reference viewpoint and a target viewpoint, and then the MSDS is formulated by integrating this inter-view-coherence compatibility function.

Assume that an image set $\tilde{\mathbf{x}}_i = \{\mathbf{x}^1_i, ..., \mathbf{x}^v_i, ..., \mathbf{x}^V_i\}$ and a corresponding latent set $\tilde{\mathbf{z}}_i = \{\mathbf{z}^1_i, ..., \mathbf{z}^v_i, ..., \mathbf{z}^V_i\}$ at iteration $i$ from views $\{1,...,v,...,V\}$ are associated with a camera pose set $\tilde{\mathbf{c}}_i = \{\mathbf{c}^1_i, ..., \mathbf{c}^v_i, ..., \mathbf{c}^V_i\}$.
$\tilde{\mathbf{z}}_{i,t}$ are noisy latents generated via a linear combination of original latents $\tilde{\mathbf{z}}_{i,0} = \tilde{\mathbf{z}}_i$ and added noises weighted by variance schedule.
The inter-view coherence is modeled using a designed compatibility function $\mathcal{C}(\tilde{\mathbf{z}}_{i,t},\tilde{\mathbf{c}}_i)$, where an image translation from the reference to the target views with a viewpoint constraint is proposed to measure the discrepancies between the images synthesized from the reference viewpoints and the rendered images of the target viewpoints. 
\begin{equation} \label{eq5}
   \mathcal{C}(\tilde{\mathbf{z}}_{i,t},\tilde{\mathbf{c}}_i) = \sum^V_{v=1} || W(\mathbf{z}^e_{i,t}, \Delta(\mathbf{c}^v_i, \mathbf{c}^e_i)) - \mathbf{z}^v_{i,t}||^2_2,
\end{equation}
where $W(.)$ is a viewpoint-conditioned image translation model (Wonder3D~\cite{long2024wonder3d}) whose parameters are frozen during optimization and serve only as a fixed cross-view consistency oracle, $\mathbf{z}^e_{i,t}$ are latents of reference images $\mathbf{x}^e_i$ at iteration $i$, and $\Delta(\mathbf{c}^v_i, \mathbf{c}^e_i)=\mathbf{c}^v_i(\mathbf{c}^e_i)^{-1}$ is the view offset between the view $v$ and the reference view $e$.
In each editing iteration, the reference view $e$ is selected as the view with the largest visible mask area of the missing tooth.
The compatible function $\mathcal{C}(\tilde{\mathbf{z}}_{i,t},\tilde{\mathbf{c}}_i)$ measures the reconstruction discrepancy between the Wonder3D-translated reference latent and the target-view latent.
The joint image distribution of multiple views from the denoising process is subsequently modeled by
\begin{equation} \label{eq6}
   p_t(\tilde{\mathbf{z}}_{i,t} | \tilde{\mathbf{c}}_i, \mathbf{m}_I, \mathbf{m}_T) = \frac{1}{Z} \exp( \mathcal{C}(\tilde{\mathbf{z}}_{i,t},\tilde{\mathbf{c}}_i) ) \prod^V_{v=1} p_t(\mathbf{z}^v_{i,t} | \mathbf{c}^v_i, \mathbf{m}_I, \mathbf{m}_T),
\end{equation}
where $Z$ is the normalization constant.

After that, the KL-divergence derived from a single view can be extended to multiple views by replacing the latent and pose variables with corresponding sets as follows:
\begin{equation} \label{eq7}
  \min_{\theta_i} D_{KL}(q^{\theta_i}_t(\tilde{\mathbf{z}}_{i,t} | \tilde{\mathbf{c}}_i, \mathbf{m}_I, \mathbf{m}_T) || p_t(\tilde{\mathbf{z}}_{i,t} | \tilde{\mathbf{c}}_i, \mathbf{m}_I, \mathbf{m}_T)).  
\end{equation}
Finally, assuming that real noise $\varepsilon^v_i$ is added during iteration $i$ and view $v$, and the score distillation function is upgraded by combining Eq.~(\ref{eq4}) and Eq.~(\ref{eq5}) into Eq.~(\ref{eq3}) to obtain the MSDS as follows:
\begin{equation} \label{eq8}
\begin{split}
\bigtriangledown_{\theta_i} L_{MSDS}(\theta_i) = \sum^V_{v=1} \mathbb{E}_{\varepsilon^v_{\Phi}, t} [\omega(i,t) (\hat{\varepsilon}^v_{\Phi}(\mathbf{z}^v_{i,t}, t, \mathbf{m}_I, \mathbf{m}_T) - \frac{\partial \mathcal{C}(\tilde{\mathbf{z}}_{i,t}, \tilde{\mathbf{c}}_i)}{\partial \mathbf{z}^v_{i,t}} - \varepsilon^v_i) \\ \frac{\partial g(\theta_i, \mathbf{c}^v_i)}{\partial \theta_i}], 
\end{split}
\end{equation}
where $\mathbb{E}[.]$ is the expectation function, $\omega(i,t)$ is the MSDS weighting function, $\varepsilon^v_i$ is the sampled Gaussian noise for view $v$, $\varepsilon^v_{\Phi}$ and $\hat{\varepsilon}^v_{\Phi}$ are corresponding noises predicted by diffusion models without and with CFG, respectively.

To ensure gradient stability during the optimization of the MSDS, the calibration of the compatibility function $\mathcal{C}(\tilde{\mathbf{z}}_{i,t},\tilde{\mathbf{c}}_i)$ is crucial. 
Since $\mathcal{C}(\tilde{\mathbf{z}}_{i,t},\tilde{\mathbf{c}}_i)$ is derived from a pre-trained Wonder3D, its gradient with respect to the latent representation, $\frac{\partial \mathcal{C}(\tilde{\mathbf{z}}_{i,t}, \tilde{\mathbf{c}}_i)}{\partial \mathbf{z}^v_{i,t}}$, may contain high-frequency noise or suffer from scale mismatches, which can potentially destabilize the SDS gradient. 
To address this issue, we introduce a robust calibration mechanism. Specifically, we normalize the gradient of $\mathcal{C}(\tilde{\mathbf{z}}_{i,t}, \tilde{\mathbf{c}}_i)$ using a temperature scaling factor $\tau$ and then apply gradient clipping to strictly bound its $L_2$ norm to a threshold. 
Furthermore, we modulate the influence of $\mathcal{C}(\tilde{\mathbf{z}}_{i,t}, \tilde{\mathbf{c}}_i)$ via a time-dependent weight $\gamma(t)$. 
This weight is initialized to a small value at high noise levels (i.e., early denoising steps) to preserve global geometric exploration, and it gradually increases as the timestep $t$ decreases to enforce local multiview coherence. 
The calibrated compatibility gradient is formulated as $\gamma(t) \cdot \mathrm{clip}\left(\frac{1}{\tau} \frac{\partial \mathcal{C}(\tilde{\mathbf{z}}_{i,t},\tilde{\mathbf{c}}_i)}{\partial \mathbf{z}^v_{i,t}}, \kappa\right)$, where $\kappa$ denotes the clipping threshold. 
This calibration strategy effectively prevents the view-translation prior from overwhelming the intrinsic diffusion prior, thereby ensuring stable and reliable convergence.

\textbf{Gradient flow from the compatibility term to NeRF parameters}.
To clarify how the compatibility term $\mathcal{C}(\tilde{\mathbf{z}}_{i,t},\tilde{\mathbf{c}}_i)$ influences the NeRF parameters $\theta_i$, we detail the full back-propagation chain below. 
The total gradient direction in Eq. (\ref{eq8}) for view $v$ is
\begin{equation} \label{eq9}
\mathbf{\delta}^v = \omega(i,t) (\hat{\varepsilon}^v_{\Phi} - \frac{\partial \mathcal{C}(\tilde{\mathbf{z}}_{i,t}, \tilde{\mathbf{c}}_i)}{\partial \mathbf{z}^v_{i,t}} - \varepsilon^v_i), 
\end{equation}
which aggregates three components: 1) the standard SDS noise residual
$\hat{\varepsilon}^v_{\Phi} - \varepsilon^v_i$, and 2) the compatibility gradient $\frac{\partial \mathcal{C}(\tilde{\mathbf{z}}_{i,t}, \tilde{\mathbf{c}}_i)}{\partial \mathbf{z}^v_{i,t}}$ that penalizes cross-view inconsistency. 
Because $\hat{\varepsilon}^v_{\Phi}$, $\varepsilon^v_i$, and $\omega(i,t)$ are all treated with the stop-gradient operator, $\mathbf{\delta}^v$ acts as a fixed target direction in latent space.
The gradient is then propagated to the NeRF parameters through the rendering and encoding chain. 
Specifically, because $\mathbf{z}^v_{i,t}$ depends on $\mathbf{z}^v_{i,t} = \sqrt{\bar{\alpha}_t} \mathcal{E}(g(\mathbf{\theta}_i,\mathbf{c}^v_i)) + \sqrt{1-\bar{\alpha}_{t}} \varepsilon^v_i$, the chain rule yields
\begin{equation} \label{eq10} 
\bigtriangledown_{\theta_i} L_{MSDS}(\theta_i) = \sum^V_{v=1} \sqrt{\bar{\alpha}_t} (\mathbf{\delta}^v)^{\top} \left. \frac{\partial \mathcal{E}(\mathbf{x})}{\partial \mathbf{x}}\right|_{\mathbf{x} = \mathbf{x}_i^v} \frac{\partial g(\theta_i, \mathbf{c}^v_i)}{\partial \theta_i},
\end{equation}
where $\frac{\partial \mathcal{E}(\mathbf{x})}{\partial \mathbf{x}}$ is the Jacobian of the frozen encoder, and $\frac{\partial g(\theta_i, \mathbf{c}^v_i)}{\partial \theta_i}$ is the Jacobian of the NeRF rendering function.
Eq. (\ref{eq10}) shows that the compatibility gradient $\frac{\partial \mathcal{C}(\tilde{\mathbf{z}}_{i,t}, \tilde{\mathbf{c}}_i)}{\partial \mathbf{z}^v_{i,t}}$ embedded in $\mathbf{\delta}^v$ directly modulates the update direction of $\theta_i$:
views exhibiting larger cross-view inconsistency receive a stronger corrective signal, thereby steering the NeRF toward a multiview-coherent geometry. 
Note that no gradient flows through the diffusion model parameters $\Phi$, the encoder/decoder parameters, or the Wonder3D parameters, are treated as fixed operators.

\begin{algorithm} 
    \caption{Multiview Editing Process} \label{algorithmMSDS}   
    \textbf{Input}: {NeRF parameters $\mathbf{\theta}_i$ at iteration $i$, 
    multiview poses $\tilde{\mathbf{c}}_i$, image encoder $\mathcal{E}$, image prompt $\mathbf{m}_I$, text prompt $\mathbf{m}_T$, and Gaussian noises $\varepsilon_i\sim \mathcal{N}(0, 1)$;}\\
    \textbf{Output}: {Updated NeRF parameters $\mathbf{\theta}_{i+1}$;}\\	
    1. Render Multiview images $\tilde{\mathbf{x}}_i = g(\mathbf{\theta}_i,\tilde{\mathbf{c}}_i$); \\
    2. Encode rendered images into latents via the frozen VAE encoder $\tilde{\mathbf{z}}^v_i = \mathcal{E}(\tilde{\mathbf{x}}^v_i)$; \\
    3. Form noisy latents $\tilde{\mathbf{z}}^v_{i,t} = \sqrt{\bar{\alpha}_{t}} \tilde{\mathbf{z}^v_i}+\sqrt{1-\bar{\alpha}_{t}} \varepsilon^v_i$; \\
    4. Compute inter-view-coherence compatibility term $\mathcal{C}(\tilde{\mathbf{z}}_{i,t},\tilde{\mathbf{c}}_i)$ using Eq.~(\ref{eq5}); \\
    5. Predict noises $\hat{\varepsilon}^v_{\Phi}$ = $\hat{\varepsilon}(\tilde{\mathbf{z}}_{i,t}, t, \mathbf{m}_I, \mathbf{m}_T)$ using the 2D diffusion model; \\
    6. Recover the denoised latent using Eq.~(\ref{eq3});\\
    7. Decode the denoised latent using the frozen VAE decoder $\mathcal{D}(.)$ to obtain the edited multiview images;\\
    8. Optimize using Eq. (\ref{eq8}) to obtain $\mathbf{\theta}_{i+1}$;\\
    \textbf{Return}: Updated NeRF parameters $\mathbf{\theta}_{i+1}$ and multiview edited images. 
\end{algorithm}

The optimization details are summarized in Algorithm~\ref{algorithmMSDS}.
The proposed approach has the following advantages:
1) Multiview SDS improves 3D consistency by explicitly modeling the inter-view coherence;
2) In addition to our proposed view-aware model, various compatibility functions can be explored to model coherence across multiple views, depending on the specific task.

\subsection{Collision Avoidance in NeRF Fine-tuning}
\begin{figure}[htbp]
\centering
\includegraphics[width=0.7\linewidth]{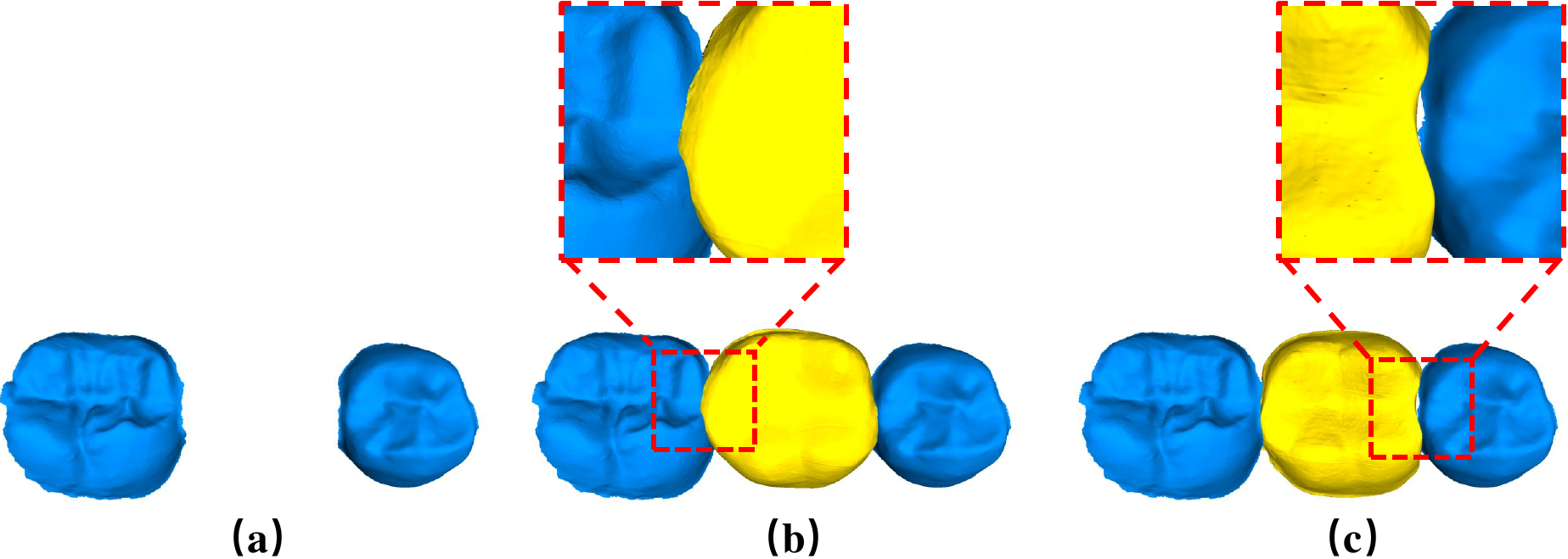} \\
\caption{\textbf{Illustration of the drawbacks in traditional collision avoidance.}
(a) A sample of the input image with a missing tooth in the middle region.
(b) An example of collision conflict in the simulated tooth represented in yellow. The region with collision conflict is enlarged for visualization.
(c) An example of a deformed tooth when a collision avoidance term is applied. The region with abnormal deformation has been enlarged for better visualization.
}\label{figCollision}
\end{figure}

Unlike normal 3D generation, simulated teeth are constrained by the surfaces of neighboring teeth and tissues. 
Collision conflicts make generated teeth difficult to embed in the oral cavity. 
Traditional methods employ a regularization term measuring the overlapping region in voxels or signed distance fields between the simulated teeth and the 3D saliency mask to penalize the collision conflict.
However, the collision avoidance term often yields odd results owing to the lack of shape prior for human teeth.
Examples are illustrated in Fig.~\ref{figCollision}. 

As different people’s teeth of the same category (molars, incisors, and canines) have fundamentally consistent shapes, separate occupancy diffusion priors are learned for different tooth categories. During NeRF fine-tuning, the prior corresponding to the target tooth category, which is obtained from the text prompt or the preprocessing segmentation result, is selected to recover the characteristics of the tooth surface while promoting consistency between the occupied space of the pseudo tooth and that of the generated tooth.
Building on Nerfbusters~\cite{warburg2023nerfbusters}, which mitigate density artifacts by comparing NeRF density cubes with denoised predictions, a diffusion-based occupancy prior is trained with the standard noise-prediction objective and sampled with the DDIM~\cite{ho2020denoising} to learn a shape prior. 
The denoised occupancy is compared with the cube generated from the predicted frames to resolve collision conflicts.

During the prior learning, the tooth mesh is voxelized into cubes, where the value $x_0$ of each cube represents either free space ($x_0=-1$) or occupied space ($x_0=1$).
The real noise $\varepsilon$ is added to the cube, and then a diffusion model U-Net represented by parameters $\pi$ is employed to obtain the predicted noise $\hat{\varepsilon}_{\pi}$, where the diffusion model is optimized by the mean square error (MSE) loss between the real added noise $\varepsilon$ and the inferred noise $\hat{\varepsilon}_{\pi}$ as follows:
\begin{equation}  \label{eq11}
    L_{mse}(\pi) = \mathbb{E}_{t,x_0, \varepsilon}[|| \hat{\varepsilon}_{\pi}(\sqrt{\bar{\alpha}_t} x_0 + \sqrt{1 - \bar{\alpha}_t} \varepsilon, t) - \varepsilon||^2_2],
\end{equation}
where $\bar{\alpha}_t$ follows a linear schedule to parameterize the noise at the timestep $t$.

In the inference stage, this shape prior recovers the function and aesthetics of the tooth shape during NeRF fine-tuning.
Assume that the NeRF density of cube $b$ at iteration $i$ is $\sigma_{i, b}$.
The density is binarized as $d_{i,b} = 2 \times \mathbb{I}\left[\sigma_{i,b}\geq \rho\right]-1$ by comparison with a threshold $\rho$, where $d_{i,b}=1$ indicates an occupied cube and 
$d_{i,b}=-1$ indicates free space.
Denoised cubes $\hat{d}_{i,b}$ are predicted by the designed diffusion model, and inconsistencies are penalized in shape prior loss when the pseudo tooth densities conflict with the generated NeRF densities.
\begin{equation} \label{eq12}
    L_{prior} =\sum_b [(1 - o_{i,b}) \sigma_{i,b} + o_{i,b} \max(\sigma_{max} - \sigma_{i,b}, 0)],
\end{equation}
where $o_{i,b} = \mathbb{I}\left[ \hat{d}_{i,b} > 0 \right]$ are the binarized results of denoised predictions in the iteration $i$ and cube $b$, $o_{i,b} = 1$ indicates an occupied cube and $o_{i,b} = 0$ indicates free space.
The densities $\sigma_{i,b}$ come from the updated NeRF without the shape prior term, and $\sigma_{max}$ is the upper bound of the density $\sigma_{i,b}$.

The NeRF fine-tuning is optimized by a linear combination of the appearance loss $L_{app}$, LPIPS loss $L_{LPIPS}$, and shape prior loss $L_{prior}$ as follows
\begin{equation} \label{eq13}
    L_{all} = L_{app} + \lambda_1 L_{LPIPS} + \lambda_2 L_{prior},
\end{equation}
where the appearance loss $L_{app}$ employs a pixelwise L2 norm between the rendered image and the corresponding edited image, the LPIPS prior $L_{LPIPS}$ measures the perceptual similarity, and $\lambda_1$ and $\lambda_2$ are coefficients.

\begin{algorithm}
\caption{NeRF Fine-tuning Process}  \label{alg:algorithm2}
    \textbf{Input}: NeRF parameters $\mathbf{\theta}_i$ at iteration $i$, multiview edited images $\tilde{\mathbf{p}}_i$ obtained from multiview editing, multiview camera poses $\tilde{\mathbf{c}}_i$, density threshold $\rho$, and density upper bound $\sigma_{max}$;\\
    \textbf{Output}: Fine-tuned NeRF parameters $\mathbf{\theta}_{i+1}$;\\   
    1. Render multiview images $\tilde{\mathbf{x}}_i$ = g($\mathbf{\theta}_i,\tilde{\mathbf{c}}_i$); \\
    2. Obtain NeRF densities $\sigma_{i} = MLP(\mathbf{\theta}_i)$ and binarized them as $d_{i,b}$; \\
    3. Obtain denoised occupancy predictions $\hat{d}_{i,b}$ = DDIM($d_{i,b}$);\\ 
    4. Compute the occupancy indicator $o_{i,b}$; \\
    5. Compute the shape prior loss $L_{prior}$ is obtained by Eq. (\ref{eq12}); \\
    \hspace*{1em} the appearance loss $L_{app}$ = MSE($\tilde{\mathbf{x}_i}$, $\tilde{\mathbf{p}}_i$); \\
    \hspace*{1em} the perceptual loss $L_{LPIPS}$ = LPIPS($\tilde{\mathbf{x}}_i$, $\tilde{\mathbf{p}}_i$); \\
    6. Optimize $\theta_i$ using $L_{all}$ by Eq. (\ref{eq13}) to obtain $\mathbf{\theta}_{i+1}$; \\
    \textbf{Return}: Fine-tuned NeRF parameters $\mathbf{\theta}_{i+1}$. 
\end{algorithm}

The optimization details are summarized in Algorithm~\ref{alg:algorithm2}.
The proposed approach has several advantages :
1) The knowledge of tooth shape is explicitly learned in the
occupancy space;
2) Regarding shape deformations as noise, a defective tooth can be renovated by a denoising process in diffusion models;
3) The effect of the shape prior can be effectively assessed by incorporating with or without the shape prior loss in the NeRF fine-tuning stage.

\section{Results}    \label{results}
\subsection{Datasets and Evaluation Criteria}
The Shining3D tooth generation dataset~\cite{wang2022tooth} includes 1416 meshes that are obtained from 3D scanning dental plaster models.
The training, validation, and testing set contain 1,150, 133, and 133 samples, respectively.
To prevent data leakage, the dataset splitting is strictly performed at the patient-level, ensuring that scans from the same patient do not appear in multiple splits.
The point cloud is extracted from the mesh and an instance segmentation approach is employed to localize the 3D region of each tooth.  
After that, the 3D region of an interested tooth is cropped, and the remaining part is used as the condition for simulation.
Each scene in the dataset includes 60 images without an interested tooth and 40 images with it.
Masks of the 2D region of the interested tooth are obtained by a tooth segmentation approach~\cite{zhao2026innovative}.

Each sample in the Aoralscan3 tooth generation dataset~\cite{tian2023revised} is an intraoral scan from an anonymous patient.
Although this dataset is designed for tooth pose estimation, the 3D region with and without an interested tooth can be paired data for tooth model design.
The construction of this dataset is similar to that of the Shining3D tooth generation dataset except that the tooth segmentation is conducted by the work~\cite{zhao2026FU-Mamba}. 
The training set, validation set, and testing set contain 1,667, 156, and 176 samples, respectively.
Similarly, the splitting is conducted at the patient-level to avoid data leakage.

\textbf{Visual Metrics}. 
Generated multiview images with rendered views from the fine-tuned NeRF are compared. 
The evaluation criteria are as follows:
\begin{equation}
    FID = \|\mathbf{\mu}_x - \mathbf{\mu}_y\|^2 + \mathrm{Tr}(\mathbf{\Sigma}_x + \mathbf{\Sigma}_y - 2(\mathbf{\Sigma}_x \mathbf{\Sigma}_y)^{1/2}),
\end{equation}
where $\mathbf{\mu}_x$ and $\mathbf{\mu}_y$ are means of edited images and rendered images, and $\mathbf{\Sigma}_x$ and $\mathbf{\Sigma}_y$ are covariance matrices of feature vectors of edited images and rendered images, respectively, all obtained from a pretrained Inception network~\cite{szegedy2015going}.

\begin{equation}
    PSNR = 10 \cdot \log_{10} \left(\frac{\text{MAX}_I^2}{\text{MSE}(\mathbf{I},\mathbf{R})}\right),
\end{equation}
where $\text{MAX}_I^2$ is the square of the maximum possible pixel value of the edited image $\mathbf{I}$, and $\mathbf{R}$ is the rendered image from the NeRF fine-tuning model.

\begin{equation}
    LPIPS = \sum_{l} \frac{1}{H_l W_l} \sum_{h,w} \left\| \mathbf{w}_l \cdot (\phi_l(\mathbf{x})_{h,w} - \phi_l(\mathbf{y})_{h,w}) \right\|^2,
\end{equation}
where $\mathbf{x}$ is the edited image, $\mathbf{y}$ is the rendered image, and $l$ is the layer of the AlexNet~\cite{krizhevsky2012imagenet}.
$H_l$ and $W_l$ are the height and width of the feature map at the $l$-th layer, respectively, and $h$ and $w$ are indices of the height and width of the feature map. 
$\mathbf{w}_l$ is a weight for the $l$-th layer, and $\phi()$ is the pretrained AlexNet.

\textbf{Collision Avoidance Metrics}. 
To quantitatively evaluate the collision avoidance performance, we introduce metrics based on the voxelized representations of the generated tooth and its neighboring teeth/oral tissues:

Overlap Volume Ratio (OVR). 
Let $\mathbf{V}_{gen}$ denote the voxel set of the generated tooth and $\mathbf{V}_{nei}$ denote the voxel set of neighboring teeth and oral tissues, then 
\begin{equation}
OVR = \frac{|\mathbf{V}_{gen} \cap \mathbf{V}_{nei}|}{|\mathbf{V}_{gen}|} \times 100\%. 
\end{equation}

Minimum Distance to Neighboring Teeth (MDN).
Let \(G\) and \(N\) denote the solid regions formed by the occupied voxels
of the generated tooth and the neighboring structures, respectively.
For a point \(x\), let \(d(x,\partial N)\) denote its Euclidean distance
in millimeters to the boundary of \(N\). For each test case, we define
\begin{equation}
    \mathrm{MDN} = \min_{x \in G} \phi_N(x),
    \qquad
    \phi_N(x) =
    \begin{cases}
        -d(x,\partial N), & x \in \operatorname{inside}(N), \\
        0,                & x \in \partial N, \\
        +d(x,\partial N), & x \notin N.
    \end{cases}
    \label{eq:mdn}
\end{equation}
Positive, zero, and negative MDN values indicate clearance, contact
without penetration, and penetration, respectively. We report the mean
MDN across test cases. Higher values indicate better collision avoidance.

\noindent\textbf{Geometric Accuracy Metrics.}
To directly assess reconstruction accuracy against the ground-truth tooth
shape, we further report the Chamfer distance (CD) and 3D
intersection-over-union (IoU). 
CD is computed over the complete tooth surfaces:
\begin{equation} \label{eq19}
CD = \frac{1}{|\mathbf{S}_{gen}|}\sum_{p \in \mathbf{S}_{gen}} \min_{q \in \mathbf{S}_{gt}} \|p-q\|_2 + \frac{1}{|\mathbf{S}_{gt}|}\sum_{q \in \mathbf{S}_{gt}} \min_{p \in \mathbf{S}_{gen}} \|p-q\|_2,
\end{equation}
where $\mathbf{S}_{gen}$ and $\mathbf{S}_{gt}$ are point sets sampled uniformly from the complete surfaces of the generated and ground-truth teeth, respectively. 
3D IoU is defined as
\begin{equation} \label{eq20}
\mathrm{3D IoU}=\frac{\left|V_{\mathrm{gen}}\cap V_{\mathrm{gt}}\right|}
{\left|V_{\mathrm{gen}}\cup V_{\mathrm{gt}}\right|}\times 100\%,
\end{equation}
where $V_{\mathrm{gt}}$ denotes the voxel set of the ground-truth tooth. 
Lower CD and higher 3D IoU indicate more accurate geometry.

\subsection{Implementation Details}
\textbf{Hardware and Random Seeds}: 
All experiments are conducted on a workstation with an Intel i9-9980X CPU, 128 GB of memory, and 4 NVIDIA GTX 4090D GPUs. 
To ensure reproducibility, we use the random seed 40-42 for all experiments, including data loading, model initialization, and diffusion sampling.

\textbf{Camera Setup and Data Preprocessing}: 
The camera setup for rendering uses a field of view of 50 degrees, with near and far planes set to 0.1 and 5.0, respectively. 
Although a minor domain gap exists between the two datasets, the fundamental geometric and anatomical characteristics of human teeth are universally consistent. 
Consequently, the tooth shape prior is trained offline using occupancy cubes constructed exclusively from the training split of the Shining3D tooth generation dataset, and the pretrained prior is subsequently used during NeRF fine-tuning on all datasets without retraining.
We train separate category-specific shape priors for molars, incisors, and canines. 
During data preprocessing, each tooth mesh is normalized to fit within a unit bounding box centered at the origin. 
Then, the cubes are augmented by random rotations and dilation of the surface to adjust the thickness.

\textbf{Baseline Configurations}: 
For a fair comparison, all baseline methods (e.g., DreamFusion, NeRFiller, Free-Editor, etc.) are evaluated using their officially released codebases. 
For all baseline methods, we use their officially released implementations and retain the recommended method-specific hyperparameters whenever applicable. Dataset-dependent settings, including input views, camera parameters, prompts, and evaluation protocols, are kept consistent across methods to ensure fair comparison.

\textbf{Multiview Image Editing}:
In multiview image editing, denoised images are sampled with 20 denoising steps.
For text and picture prompts, the classifier-free guiding weights $s$ is 1.5.
The compatibility function in Eq.~\ref{eq5} is constructed using the pretrained Wonder3D model, which is kept frozen throughout all experiments. 
In each editing iteration, the reference view is selected as the rendered view with the largest visible mask area of the missing-tooth region. 
The relative camera offset is computed from the camera extrinsics and provided as the pose condition. 
The compatibility gradient is calibrated using $\tau=1.0$, clipping threshold $\kappa=1.0$, and a time-dependent weight $\gamma(t)$ that increases linearly from 0.1 to 1.0 as the noise level decreases.

\textbf{Exact NeRF Configuration}: 
The NeRF architecture consists of an 8-layer MLP (256 hidden dimensions) for density prediction and a 4-layer MLP for color rendering. 
We employ positional encoding with 4 frequencies for view directions and 10 frequencies for spatial positions. 
During rendering, we sample 64 points along each ray for coarse sampling and 128 points for fine sampling.

\textbf{Optimizer Settings and Batch Sizes}: 
Each tooth mesh is voxelized into an occupancy cube with resolution $256^3$, where occupied voxels are 1 and free voxels are -1. 
The diffusion model uses $T=1000$ timesteps and a linear noise schedule. 
Each category-specific diffusion U-Net is trained for 500 epochs using the AdamW optimizer with a learning rate of $1\times10{-4}$, a weight decay of $1\times10^{-5}$, and a batch size of 16. 
The training objective is the MSE noise-prediction loss in Eq.~(\ref{eq11}), and gradient clipping with a maximum norm of 1.0 is applied. 
During inference, a DDIM sampler performs with 20 denoising steps is employed to produce the occupancy.
The threshold $\rho = 0.01$, the weight $\lambda_1 = 4.0$, and the weight $\lambda_2 = 12.0$ are determined.

\textbf{Collision Avoidance Metrics}: 
For collision avoidance metrics, the generated tooth mesh and the neighboring tooth mesh are voxelized at a resolution of $256^3$. 
The 3D saliency mask is obtained by dilating the neighboring teeth surfaces with a margin of 0.1 mm to account for the space of the periodontal ligament. 
Surface voxels $\partial \mathbf{V}$ are extracted using a 6-connectivity criterion. 
All distance-based metrics are reported in millimeters (mm).
For geometric accuracy, the generated tooth mesh is extracted from the fine-tuned NeRF by marching cubes on the same $256^3$ grid with the density threshold $\rho$ = 0.01, and 10,000 points are uniformly sampled from each of the generated and ground-truth tooth surfaces to compute CD in millimeters. 
The generated and ground-truth teeth share the normalized coordinate frame of the surrounding dentition, so no registration is applied. 
Both metrics are averaged over all test samples.

\textbf{Statistical Reliability:}
To ensure the statistical reliability of our results, some quantitative evaluations are independently repeated three times with different random seeds. 
We report the mean and standard deviation (Mean $\pm$ Std) in the main tables. 
Furthermore, paired t-tests are conducted to verify the statistical significance of the improvements over the strongest baselines, confirming that our method achieves gains across all key metrics.

\subsection{Ablation Study}
\begin{figure}[htbp]
  \centering
  \includegraphics[width=0.6\linewidth]{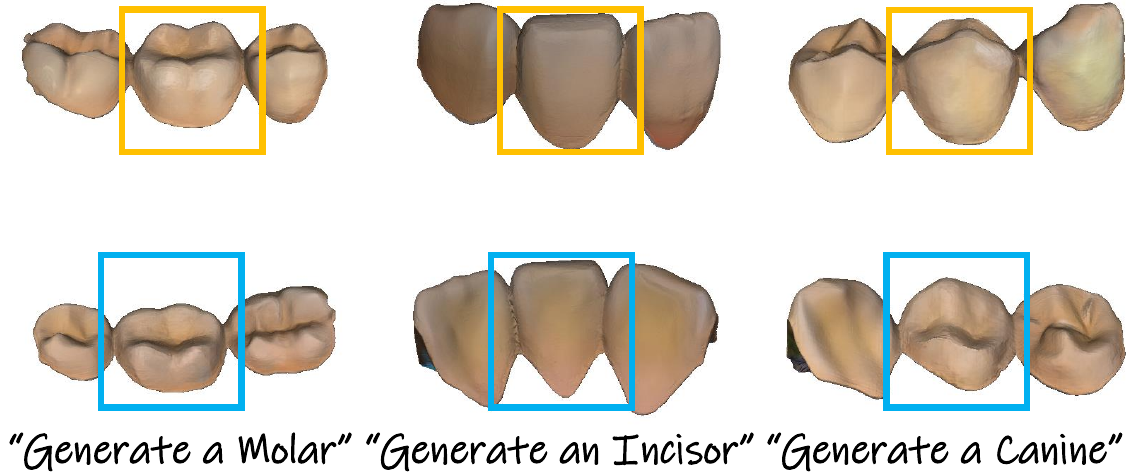}
  \caption{\textbf{Illustration of the impact of prompts.} 
  Each row is a sample and each column represents a specific tooth category. 
  Orange and blue boxes highlight the generated teeth.}
  \label{fig_ablation_prompt}
\end{figure}

\textbf{Text Prompt}.
The impact of different prompts or tooth categories is illustrated in Fig.~\ref{fig_ablation_prompt}, for instance, "generate a molar".
Each row represents a sample and each column represents a specific tooth category. 
The results demonstrate the robustness in different tooth categories.

\begin{figure*}[htbp]
\centering 
\includegraphics[width=0.99\linewidth]{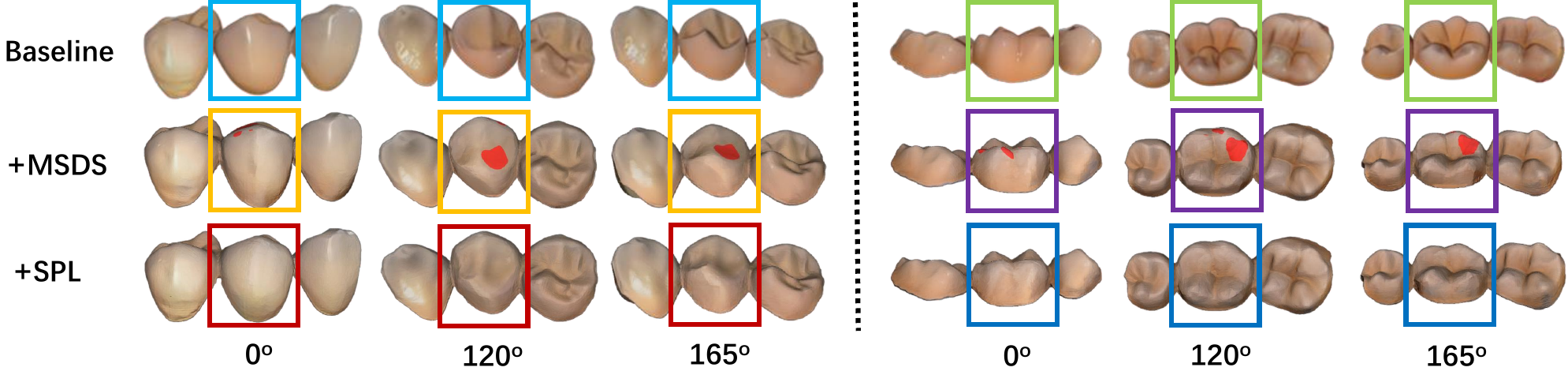}  
\caption{\textbf{Evaluation of the proposed modules on the Shining3D tooth dataset.}
The results of the two samples are divided by the black dotted line.
Colorful bounding boxes are used for comparison of multiview consistency.
The red regions represent collision conflicts.
SPL represents shape prior loss.
MSDS improves the multiview consistency, whereas SPL reduces geometric overlap. Each scene is used for evaluation.}\label{figEffectiveness}
\end{figure*}

\textbf{Effectiveness}.
First, DreamFusion~\cite{poole2022dreamfusion} with SDS generates differential results for different views, which are reported in Table~\ref{tab_effect} and illustrated in Fig.~\ref{figEffectiveness}.

Table~\ref{tab_effect} and Fig.~\ref{figEffectiveness} demonstrate that MSDS improves multiview consistency. 
With MSDS held fixed, adding SPL reduces OVR from 6.15\% to 1.86\% and CD from 0.60 to 0.32 mm on Shining3D. 
In the module ablation, removing SPL increases CD from 0.32 to 0.60 mm, whereas removing MSDS increases it to 0.41 mm, indicating that the shape prior contributes most to geometric accuracy while multiview coherence provides complementary gains. 
The examples in Fig.~\ref{figEffectiveness} show reduced overlap with neighboring structures. 

\begin{table}[htbp]
\caption{\textbf{Effectiveness comparison of improved modules on the Shining3D tooth generation dataset.} MSDS represents multiview score distillation sampling. SPL represents shape prior loss. $\downarrow$/$\uparrow$ means lower/higher is better.}
\label{tab_effect}
\tiny 
\centering
\begin{tabular}{ccccccccc}
\toprule
SDS         &MSDS         &SPL        &FID$\downarrow$ &LPIPS$\downarrow$ &OVR$\downarrow$ &MDN$\uparrow$ &CD$\downarrow$ &3D IoU$\uparrow$\\
\midrule
\checkmark & & &279.25$\pm$1.82 &0.74$\pm$0.02 &8.72$\pm$0.21 &-1.13$\pm$0.14 &0.75$\pm$0.04 &60.42$\pm$1.01\\
&\checkmark & &199.69$\pm$0.95 &0.63$\pm$0.02 &6.15$\pm$0.38 &-0.80$\pm$0.11 &0.60$\pm$0.03 &67.63$\pm$0.83\\
& &\checkmark &270.44$\pm$1.50 &0.72$\pm$0.02 &3.24$\pm$0.25 &-0.42$\pm$0.09 &0.41$\pm$0.03 &76.94$\pm$0.75\\
&\checkmark &\checkmark &\cellcolor{blue!10}\textbf{190.71}$\pm$1.12 &\cellcolor{blue!10}\textbf{0.62}$\pm$0.01 
&\cellcolor{blue!10}\textbf{1.86}$\pm$0.18   
&\cellcolor{blue!10}\textbf{-0.24}$\pm$0.06  
&\cellcolor{blue!10}\textbf{0.32}$\pm$0.02  
&\cellcolor{blue!10}\textbf{81.25}$\pm$0.57\\
\bottomrule
\end{tabular}
\end{table}

\textbf{Shape-prior Sensitivity Analysis}.
To evaluate the robustness of the shape constraint, we conduct ablation studies on the shape-prior module.  

Voxel resolution of the shape prior. 
Table~\ref{tab_resolution} reports the performance under different occupancy-cube resolutions. 
When the resolution increases from $64^3$ to $256^3$, the collision-related metrics consistently improve.  
Further increasing the resolution to $512^3$ yields only marginal improvements, while increasing the training memory and computational cost.

\begin{table}[htbp]
  \centering
  \caption{\textbf{Ablation of the occupancy-cube resolution of the diffusion-based shape prior on the Shining3D tooth generation dataset.}
  $\downarrow$/$\uparrow$ means lower/higher is better.}
  \label{tab_resolution}
\tiny 
\begin{tabular}{ccccccc}
\toprule
Shape-prior resolution  &LPIPS$\downarrow$   &PSNR$\uparrow$      &OVR$\downarrow$   &MDN$\uparrow$ &CD$\downarrow$ &3D IoU$\uparrow$\\
\midrule
$64^3$  &0.64$\pm$0.01 &18.21$\pm$0.38 &3.42$\pm$0.27 &-0.44$\pm$0.10 &0.42$\pm$0.05 &76.33$\pm$0.62\\
$128^3$ &0.63$\pm$0.02 &18.36$\pm$0.34 &2.47$\pm$0.24 &-0.32$\pm$0.08 &0.36$\pm$0.03 &79.21$\pm$0.63\\
$256^3$ &0.62$\pm$0.01 &18.46$\pm$0.32 &1.86$\pm$0.18 &-0.24$\pm$0.06 &0.32$\pm$0.02 &81.25$\pm$0.57\\
$512^3$ &0.62$\pm$0.01 &18.43$\pm$0.35 &1.79$\pm$0.18 &-0.23$\pm$0.06 &0.31$\pm$0.02 &81.42$\pm$0.58\\
\bottomrule
\end{tabular}
\end{table}

Weight of the shape-prior loss. 
Table~\ref{tab_lambda_2} reports results under different values of $\lambda_2$.
Increasing $\lambda_2$ significantly improves collision avoidance. 
The default setting, $\lambda_2=12$, achieves a favorable balance between collision avoidance and visual quality. 
Further increasing $\lambda_2$ to 16 or 24 slightly lowers OVR and increases MDN toward zero, while LPIPS and PSNR deteriorate, indicating that an excessively strong shape constraint may over-regularize the generated tooth and harm fine visual details.

\begin{table}[htbp]
  \centering
  \caption{\textbf{Ablation of the shape-prior loss weight $\lambda_2$ on the Shining3D tooth generation dataset.}
  $\downarrow$/$\uparrow$ means lower/higher is better.}
  \label{tab_lambda_2}
\tiny 
\begin{tabular}{ccccccc}
\toprule
Shape-prior weight $\lambda_2$  &LPIPS$\downarrow$   &PSNR$\uparrow$      &OVR$\downarrow$ &MDN$\uparrow$ &CD$\downarrow$ &3D IoU$\uparrow$\\
\midrule
0  &0.63$\pm$0.02 &18.33$\pm$0.42 &6.15$\pm$0.38 &-0.80$\pm$0.11 &0.60$\pm$0.03 &67.63$\pm$0.83\\
4  &0.62$\pm$0.01 &18.40$\pm$0.34 &3.02$\pm$0.24 &-0.39$\pm$0.09 &0.39$\pm$0.03 &77.60$\pm$0.64\\
8  &0.62$\pm$0.01 &18.44$\pm$0.35 &2.31$\pm$0.23 &-0.30$\pm$0.08 &0.35$\pm$0.02 &79.71$\pm$0.59\\
12 &0.62$\pm$0.01 &18.46$\pm$0.32 &1.86$\pm$0.18 &-0.24$\pm$0.06 &0.32$\pm$0.02 &81.25$\pm$0.57\\
16 &0.63$\pm$0.02 &18.31$\pm$0.40 &1.84$\pm$0.18 &-0.23$\pm$0.06 &0.31$\pm$0.02 &81.52$\pm$0.56\\
24 &0.65$\pm$0.01 &18.10$\pm$0.43 &1.81$\pm$0.17 &-0.22$\pm$0.05 &0.31$\pm$0.02 &81.64$\pm$0.54\\
\bottomrule
\end{tabular}
\end{table}

Category-specific vs. shared shape priors.  
Table~\ref{tab_Category} shows that the shared prior still reduces collision conflicts compared with the no-prior setting, indicating that the occupancy-space diffusion prior captures common geometric properties of human teeth. 
However, category-specific priors achieve the best performance, reducing OVR to 1.86\%. 
This demonstrates that incorporating category-specific anatomical knowledge further improves the reliability of the shape constraint.
In all main quantitative comparisons, we use category-specific shape priors by default. 

\begin{table}[htbp]
  \centering
  \caption{\textbf{Comparison of shared, category-conditional, and category-specific shape priors on the Shining3D tooth generation dataset.}
  $\downarrow$/$\uparrow$ means lower/higher is better.}
\label{tab_Category}
\footnotesize 
\begin{tabular}{ccccccc}
\toprule
Shape-prior type  &LPIPS$\downarrow$ &PSNR$\uparrow$ &OVR$\downarrow$ &MDN$\uparrow$ &CD$\downarrow$ &3D IoU$\uparrow$\\
\midrule
Shared prior              &0.64 &18.24 &2.58 &-0.34 &0.36 &78.9\\
Category-conditional prior&0.63 &18.35 &2.12 &-0.28 &0.34 &80.3\\
Category-specific priors  &0.62 &18.46 &1.86 &-0.24 &0.32 &81.2\\
\bottomrule
\end{tabular}
\end{table}

\subsection{Evaluation of the Tooth Generation Datasets}
\textbf{Quantitative Comparison}.
Several multiview editing approaches are compared with our approach in Table~\ref{tabShining}.
Methods~\cite{weber2024nerfiller,shahbazi2024inserf,patashnik2024consolidating,karim2023free} interact and align images or latents from different viewpoints using an ensemble or an attention mechanism, achieving similar effects on multiview consistency.
The methods~\cite{mirzaei2023spin,rojas2024datenerf,dong2024vica,chen2024mvip} combine depth or normal information to ensure high-quality geometry editing.
However, these methods are mainly designed for general-purpose multiview editing and do not explicitly encode the anatomical constraints of human teeth. 
On Shining3D, these methods exhibit voxel overlap with neighboring structures, as reflected in their OVR values. 
CMD~\cite{li2025cmd} further explores controllable multiview generation, while Instant3dit~\cite{barda2025instant3dit} emphasizes fast instruction-guided editing. 
Nevertheless, both methods lack a dental-specific shape prior and therefore cannot reliably avoid collision conflicts in the narrow feasible space between adjacent teeth. 
Among methods with available results, MCSP achieves the lowest FID, OVR, and CD and the highest MDN on both datasets. It also achieves the highest 3D IoU on Shining3D.

\begin{table}[htbp]
  \centering
  \caption{\textbf{Quantitative comparison on the Shining3D tooth generation dataset and the Aoralscan3 tooth generation dataset.} $\downarrow$/$\uparrow$ means lower/higher is better.}
\label{tabShining}
\tiny 
\begin{tabular}{lccccccccc}
\toprule
\multirow{2}{*}{Approach}  &\multicolumn{5}{c}{Shining3D}  &\multicolumn{4}{c}{Aoralscan3} \\
\cmidrule(lr){2-6}\cmidrule(lr){7-10}
&FID$\downarrow$ &OVR$\downarrow$ &MDN$\uparrow$ &CD$\downarrow$ &3D IoU$\uparrow$
&FID$\downarrow$ &OVR$\downarrow$ &MDN$\uparrow$ &CD$\downarrow$\\
\midrule
DreamFusion~\cite{poole2022dreamfusion} &279.25 &8.72 &-1.13 &0.75 &60.4 
&288.25 &9.14 &-1.19 &0.79\\
\midrule
Free-Editor~\cite{karim2023free}        &244.66 &7.82 &-1.02 &0.70 &63.0
&254.54 &8.91 &-1.16 &0.79\\
InseRF~\cite{shahbazi2024inserf}        &221.37 &7.15 &-0.93 &0.64 &65.6 
&232.25 &8.22 &-1.07 &0.73\\
QNeRF~\cite{patashnik2024consolidating} &220.78 &-    &-     &-    &- 
&232.92 &- &- &-\\
NeRFiller~\cite{weber2024nerfiller}     &219.82 &6.93 &-0.90 &0.63 &66.1 
&230.19 &7.85 &-1.02 &0.71\\
\midrule
SPIn-NeRF~\cite{mirzaei2023spin}        &220.62 &7.08 &-0.92 &0.63 &66.1 
&233.66 &8.14 &-1.06 &0.72\\
ViCA-NeRF~\cite{dong2024vica}           &215.77 &6.41 &-0.83 &0.63 &66.1 
&224.15 &7.33 &-0.95 &0.72\\
DATENeRF~\cite{rojas2024datenerf}       &210.61 &5.87 &-0.76 &0.58 &68.3 
&220.72 &6.71 &-0.87 &0.66\\
MVIP-NeRF~\cite{chen2024mvip}           &205.98 &5.52 &-0.72 &0.55 &69.8 
&215.37 &6.28 &-0.82 &0.63\\
\midrule
CSD-Edit~\cite{kim2023collaborative}    &223.18 &7.36 &-0.96 &0.65 &65.2 
&233.30 &8.45 &-1.10 &0.75\\
Instant3dit~\cite{barda2025instant3dit} &216.83 &6.74 &-0.88 &0.63 &66.1 
&226.41 &7.68 &-1.00 &0.72\\
VcEdit~\cite{wang2024view}              &214.52 &6.18 &-0.80 &0.61 &67.0 
&223.87 &7.02 &-0.91 &0.69\\
CMD~\cite{li2025cmd}                    &207.69 &5.93 &-0.77 &0.59 &67.9 
&217.24 &6.55 &-0.85 &0.65\\
MVEdit~\cite{chen2024generic}           &202.34 &4.87 &-0.63 &0.50 &71.9 
&212.45 &5.46 &-0.71 &0.56\\
\midrule
Diff-OSGN~\cite{wang2025diff}           &225.43 &5.61 &-0.73 &0.49 &72.6 
&235.18 &6.34 &-0.82 &0.55\\
DM-CFO~\cite{tian2026DM-CFO}            &212.56 &3.42 &-0.44 &0.42 &76.3 
&222.87 &3.98 &-0.52 &0.49\\
Ours   &\cellcolor{blue!10}\textbf{190.71} &\cellcolor{blue!10}\textbf{1.86} &\cellcolor{blue!10}\textbf{-0.24} &\cellcolor{blue!10}\textbf{0.32} &\cellcolor{blue!10}\textbf{81.2} 
&\cellcolor{blue!10}\textbf{208.71} &\cellcolor{blue!10}\textbf{2.14} &\cellcolor{blue!10}\textbf{-0.28} &\cellcolor{blue!10}\textbf{0.37}\\
\bottomrule
\end{tabular}
\end{table}

Among the dental-specific baselines, Diff-OSGN~\cite{wang2025diff} achieves reasonable visual quality but exhibits a high Overlap Volume Ratio (OVR: 5.61\% on Shining3D). 
DM-CFO~\cite{tian2026DM-CFO} substantially reduces overlap through its collision-free optimization (OVR: 3.42\%), yet it still underperforms our method. 
In contrast, MCSP integrates the shape prior directly into the NeRF fine-tuning loop, which yields the lowest OVR (1.86\%) while maintaining the best visual quality.

In geometric accuracy, MCSP achieves the lowest CD (0.32 mm on Shining3D and 0.37 mm on Aoralscan3) and the highest IoU (81.2\% on Shining3D), reducing CD by 23.8\% relative to the strongest baseline DM-CFO on Shining3D. These results confirm that the improvements in visual metrics are accompanied by genuinely more accurate 3D geometry.

\begin{figure*}[htbp]
\centering 
\includegraphics[width=0.95\linewidth]{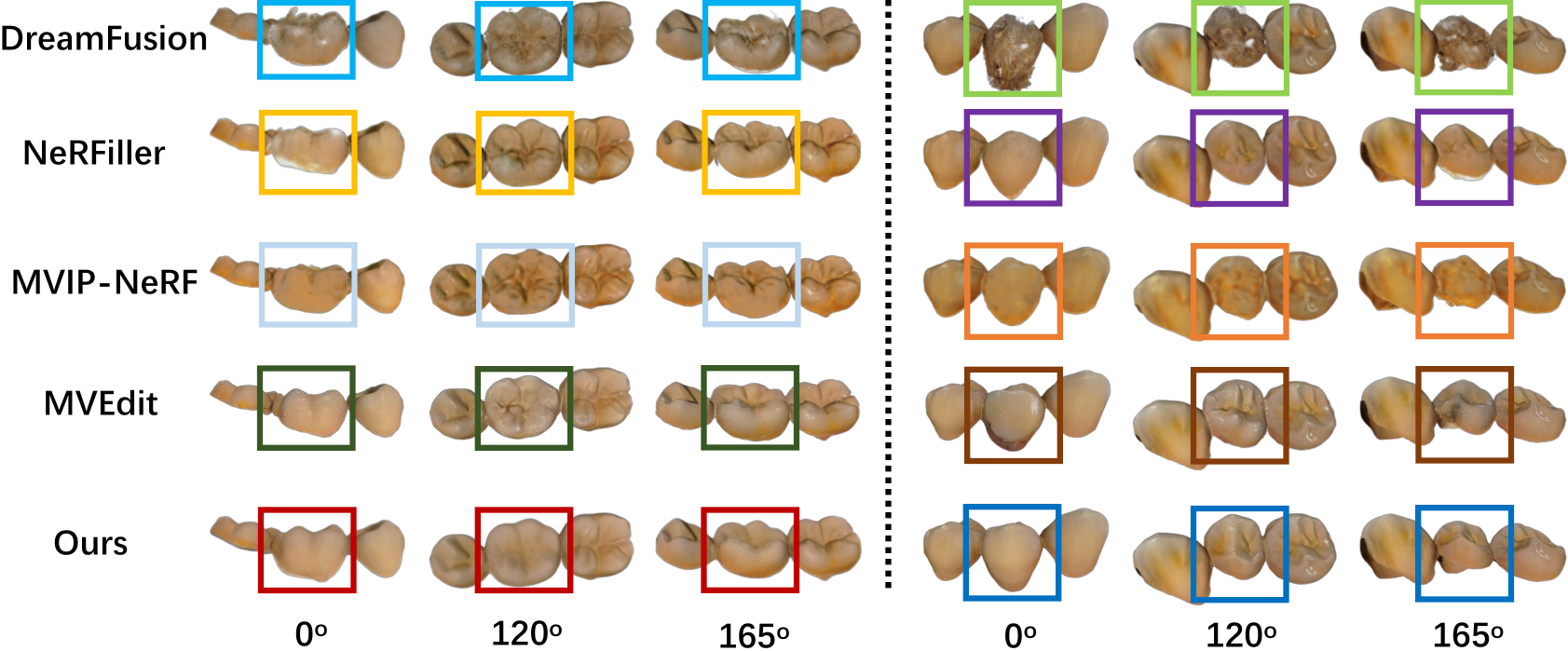} \\
\caption{\textbf{Qualitative comparisons between DreamFusion, NeRFiller, MVIP-NeRF, MVEdit, and our approach on the Shining3D tooth generation dataset are illustrated.}
The results of the two samples are divided by the black dotted line.
Colorful bounding boxes are used for comparison of multiview consistency.}\label{figShining3D}
\end{figure*}

\textbf{Qualitative Comparison}.
Qualitative comparisons between DreamFusion, NeRFiller, MVIP-NeRF, MVEdit, and our approach on the Shining3D tooth generation dataset are also illustrated in Fig.~\ref{figShining3D}.
Our approach produces generated teeth that seamlessly blend with the surrounding teeth, yielding visually coherent and high-quality editing results, which outperforms mainstream approaches using SDS, by effectively enhancing multiview consistency and tooth shape prior.

\textbf{User Study}.
To evaluate the perceptual quality of the generated teeth, we conducted a controlled user study involving 31 participants, including 12 researchers working on computer vision and 3D graphics, 8 dentists with clinical experience, and 11 graduate students in computer science. 

We randomly selected 27 testing scenes from the Shining3D and Aoralscan3 datasets. 
For each scene, four competing methods (DreamFusion, NeRFiller, MVIP-NeRF, and the proposed method) were presented in a randomized order. 
Each criterion was scored using a 10-point Likert scale, where 1 indicates the worst quality and 10 indicates the best quality.

For each scene, participants independently evaluated the generated results according to three criteria:
(1) 3D consistency, assessing whether the generated tooth remained geometrically consistent across different viewpoints;
(2) Collision avoidance, measuring whether the generated tooth naturally fit adjacent teeth without obvious geometric conflicts;
(3) Text fidelity, evaluating whether the generated tooth complied with the editing instruction.

\begin{figure}[htbp]
\centering
\includegraphics[width=0.7\linewidth]{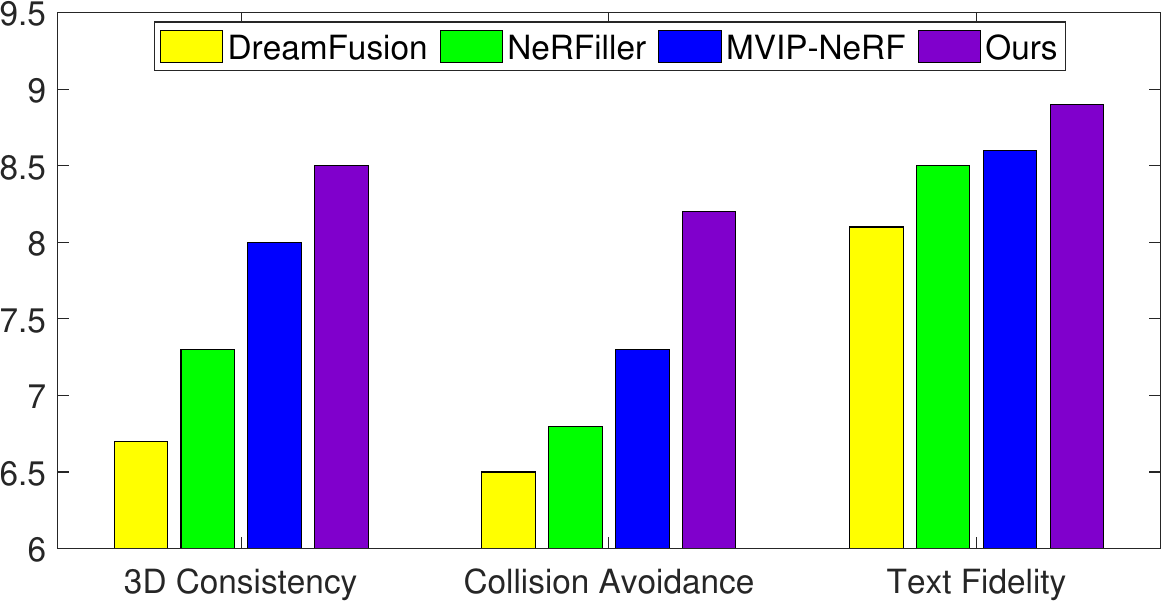}
\caption{\textbf{User Study.}
In a comprehensive user study encompassing three evaluation criteria that are 3D consistency, collision avoidance, and text fidelity, our approach achieves the highest scores of all the criteria. Each bar averages 831 valid participant-scene ratings on the 10-point Likert scale.}\label{figUser}
\end{figure}

Each participant was assigned all 27 scenes, and each participant-scene questionnaire contained 4 methods $\times$ 3 criteria = 12 items, giving 31 $\times$ 27 = 837 questionnaires (10,044 ratings). 
Six incomplete participant–scene questionnaires were excluded in full, leaving 831 complete questionnaires and 9,972 observed ratings. 
Each bar in Fig.~\ref{figUser} is the arithmetic mean of the 831 raw 10-point scores. 
For inter-rater agreement, the ratings were mapped to three ordinal levels (1-4, 5-7, 8-10), and each scene-method-criterion combination was treated as a subject (N = 324) rated by $n_i \in \{30, 31\}$ participants.  
To assess annotation consistency, we additionally computed Fleiss' Kappa, yielding a value of 0.74, which indicates substantial agreement among raters.
As illustrated in Fig.~\ref{figUser}, our method was predominantly preferred in relation to these metrics.
Notably, the subjective collision avoidance scores in the user study are consistent with the quantitative OVR. 

\textbf{Resource Consumption}.
In terms of resource usage, the proposed approach reliably reduces Janus artifacts in various view-aware models, albeit at a marginally higher computational cost than SDS does, which requires an extra 0.2 GB of memory and an hour for training.

\subsection{Discussion}
Our approach iterates diffusion model-based multiview editing and shape priors guided NeRF fine-tuning to simulate a missing tooth model from multiview observations of the surrounding dentition, camera poses, and editing prompts.

The experimental results on two tooth generation datasets demonstrate the effectiveness of our approach.
Specifically, multiview consistency has improved by a margin in multiview editing, as the multiview SDS jointly models the image distribution from different viewpoints simultaneously.
In addition, the collision conflict is alleviated by incorporating the shape prior based on a diffusion model in NeRF fine-tuning.
On Shining3D, adding SPL to MSDS reduces OVR from 6.15\% to 1.86\% and increases mean signed MDN from -0.80 mm to -0.24 mm (Table~\ref{tab_effect}). The negative mean indicates residual overlap in the voxelized models. Its clinical acceptability was not evaluated. 
These results confirm that the diffusion-based shape prior substantially constrains the generated tooth geometry toward the feasible oral space, complementing the visual evidence presented in Figs.~\ref{figCollision} and \ref{figEffectiveness}.

Due to gradient misalignment across numerous views in the SDS, the SDS encounters multifaced Janus difficulties in multiview editing. 
Our approach addresses these concerns by providing a compatibility term to assure inter-view coherence.
The Wonder3D compatibility function employs reconstruction loss to estimate 3D consistency, which effectively measures the compatibility of images from different views. 
Thus, the MSDS affects texture quality in addition to directing geometric structural modifications.

In NeRF fine-tuning, the use of a 3D diffusion network as a local geometric prior is a critical innovation that addresses the challenge of collision conflict.
Tooth priors are derived from a trained 3D diffusion model to predict the geometry of objects based on their spatial distribution and density.
The iterative refinement of the denoising process in the diffusion model helps to achieve a clearer and more accurate representation of the scene geometry.

A critical advantage of our diffusion-based shape prior is its robust generalization across different scanning domains. 
As demonstrated in Table~\ref{tabShining}, the prior trained solely on the Shining3D dataset effectively constrains the generated teeth on the Aoralscan3 dataset, obtaining OVR to be 2.14\% and MDN to be -0.28 mm. 
This indicates that the prior successfully learns the universal anatomical constraints of human dentition rather than overfitting to the specific noise patterns, resolution artifacts, or distribution biases of a single dataset. 

\begin{figure}[htbp]
  \centering
\includegraphics[width=0.7\linewidth]{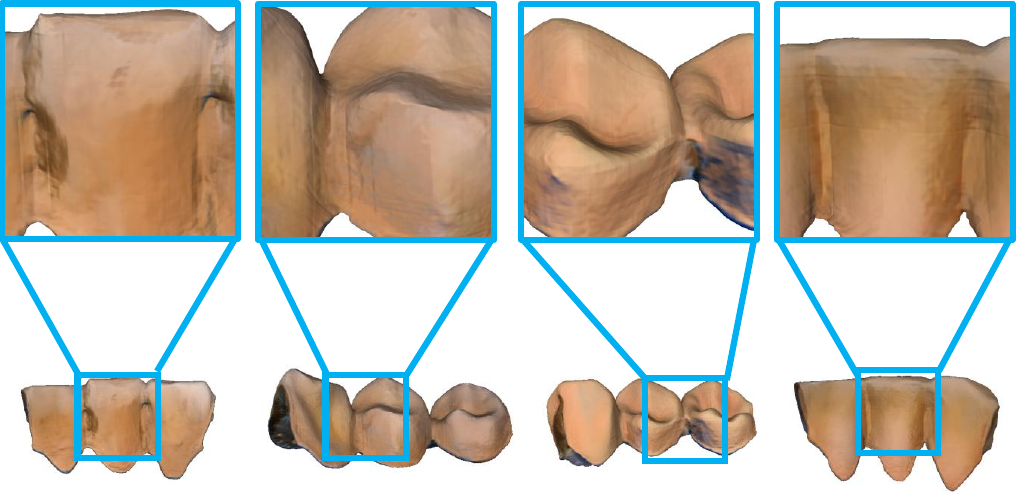}
  \caption{\textbf{Illustration of the drawbacks in our approach.}
  The generated tooth may adhere to neighboring teeth.}
  \label{fig_drawback}
\end{figure}

Although our approach improves the quality and robustness of tooth generation, some limitations need to be addressed.
In NeRF fine-tuning, the generated tooth may adhere to neighboring teeth because of the high similarity in appearance between the generated tooth and its neighbors.
Examples are illustrated in Fig.~\ref{fig_drawback}.
The shape prior partially alleviates this issue by incorporating geometric and semantic knowledge of the tooth model. However, the problem of tooth adherence still exists between neighboring teeth. 
The segment anything model can be employed in NeRF fine-tuning to avoid tooth adherence by providing objectness guidance.

Moreover, the inference efficiency still needs improvement.
Currently, our approach requires approximately 10 minutes to generate a single tooth, including 8 seconds for diffusion model-based multiview editing and 10 minutes for NeRF fine-tuning.
Longer inference times test the patience of both patients and dentists, increase the cost of patient-doctor communication, and reduce the overall efficiency of dental procedures.
Future works will explore alternative 3D representations, such as 3D Gaussian splatting for efficient 3D generation and editing from multi-view images.

In addition, although the integration of Wonder3D significantly enhances multiview consistency, the compatibility function exhibits specific failure modes in extreme oral scenarios. 
Since Wonder3D is primarily trained on general 3D objects, it may struggle with severe self-occlusions and highly non-convex geometries typical of dental arches. 
In such cases, the view-translation module may generate plausible but geometrically inconsistent latents, leading to erroneous compatibility penalties that distort the tooth surface.  
Future work could mitigate these failure modes by fine-tuning the view-translation module specifically on dental datasets or incorporating explicit geometric constraints into the compatibility function.

\section{Conclusion}  \label{conclusion}
In this work, a multiview SDS is proposed for 3D consistent tooth generation, which simultaneously performs multiview optimization and takes inter-view coherence into consideration, and the tooth shape prior reduces geometric overlap during NeRF fine-tuning.
The experimental results on two tooth generation datasets demonstrate that our approach significantly enhances 3D coherence while maintaining the geometry features of the human tooth.
Despite these improvements, several limitations remain, including tooth adherence, residual penetration whose clinical implications require further evaluation, inference efficiency, and the view-translation module in extreme oral scenarios. 
In future work, 3D Gaussian Splatting can be explored for fast and accurate instance-level editing to improve inference speed, and the Segment Anything Model (SAM) can be employed in NeRF fine-tuning to provide objectness guidance for mitigating tooth adherence. Additionally, patient-specific conditional shape priors warrant further investigation to enhance clinical applicability.

\section*{CRediT Authorship Contribution Statement}
\textbf{Yan Tian}: Conceptualization, Methodology, Formal analysis, Writing - original draft preparation.
\textbf{Qiutao Song}, \textbf{Zhaocheng Xu}: Software, Data curation.
\textbf{Weiping Ding}, \textbf{Mahmoud Hassaballah}, \textbf{Karen Egiazarian}, \textbf{Aura Conci}, \textbf{Abdulkadir Sengur}, \textbf{Leszek Rutkowski}: Writing - review \& editing.

\section*{Declaration of Competing Interest}
All authors declare that they have no conflicts of interest regarding the publication of this paper.

\section*{Availability of Data and Materials} 
The data that support the findings of this study are available from the corresponding author upon reasonable request.

\section*{Acknowledge}
This work was supported by the Natural Science Foundation of Zhejiang Province (No. LZ24F020001), the Opening Foundation of the State Key Laboratory of Oral \& Maxillofacial Reconstruction and Regeneration (NO:2025KA10), and Fujian Key Laboratory of Oral Diseases \& Fujian Provincial Engineering Research Center of Oral Biomaterial \& Institute of oral homeostasis (No. 2026SZA03).

\bibliography{mybibfile1}

@inproceedings{barda2025instant3dit,
  title={Instant3dit: Multiview inpainting for fast editing of {3D} objects},
  author={Barda, Amir and Gadelha, Matheus and Kim, Vladimir G and Aigerman, Noam and Bermano, Amit H and Groueix, Thibault},
  booktitle={Proceedings of the IEEE/CVF Conference on Computer Vision and Pattern Recognition},
  pages={16273--16282},
  year={2025}
}

@article{chen2024generic,
  title={Generic {3D} diffusion adapter using controlled multi-view editing},
  author={Chen, Hansheng and Shi, Ruoxi and Liu, Yulin and Shen, Bokui and Gu, Jiayuan and Wetzstein, Gordon and Su, Hao and Guibas, Leonidas},
  journal={arXiv preprint arXiv:2403.12032},
  year={2024}
}

@inproceedings{chen2024mvip,
  title={{MVIP-NeRF}: Multi-view {3D} inpainting on nerf scenes via diffusion prior},
  author={Chen, Honghua and Loy, Chen Change and Pan, Xingang},
  booktitle={Proceedings of the IEEE/CVF Conference on Computer Vision and Pattern Recognition},
  pages={5344--5353},
  year={2024}
}

@article{ding2023morphology,
  title={Morphology and mechanical performance of dental crown designed by {3D-DCGAN}},
  author={Ding, Hao and Cui, Zhiming and Maghami, Ebrahim and Chen, Yanning and Matinlinna, Jukka Pekka and Pow, Edmond Ho Nang and Fok, Alex Siu Lun and Burrow, Michael Francis and Wang, Wenping and Tsoi, James Kit Hon},
  journal={Dental Materials},
  volume={39},
  number={3},
  pages={320--332},
  year={2023}
}

@inproceedings{ding2026fullpart,
  title={{FullPart}: Generating each {3D} part at full resolution},
  author={Ding, Lihe and Dong, Shaocong and Li, Yaokun and Gao, Chenjian and Chen, Xiao and Han, Rui and Kuang, Yihao and Zhang, Hong and Huang, Bo and Huang, Zhanpeng and others},
  booktitle={International Conference on Learning Representations},
  volume={2026},
  pages={45856--45876},
  year={2026}
}

@article{dong2024vica,
  title={{ViCA-NeRF}: View-consistency-aware {3D} editing of neural radiance fields},
  author={Dong, Jiahua and Wang, Yu-Xiong},
  journal={Advances in Neural Information Processing Systems},
  volume={36},
  pages={61466--61477},
  year={2024}
}

@inproceedings{dong2025one,
  title={From one to more: Contextual part latents for {3D} generation},
  author={Dong, Shaocong and Ding, Lihe and Chen, Xiao and Li, Yaokun and Wang, Yuxin and Wang, Yucheng and Wang, Qi and Kim, Jaehyeok and Gao, Chenjian and Huang, Zhanpeng and others},
  booktitle={IEEE/CVF International Conference on Computer Vision},
  pages={8230--8240},
  year={2025}
}

@inproceedings{haque2023instruct,
  title={{Instruct-NeRF2NeRF}: Editing {3D} scenes with instructions},
  author={Haque, Ayaan and Tancik, Matthew and Efros, Alexei A and Holynski, Aleksander and Kanazawa, Angjoo},
  booktitle={Proceedings of the IEEE/CVF International Conference on Computer Vision},
  pages={19740--19750},
  year={2023}
}

@article{ho2020denoising,
  title={Denoising diffusion probabilistic models},
  author={Ho, Jonathan and Jain, Ajay and Abbeel, Pieter},
  journal={Advances in Neural Information Processing Systems},
  volume={33},
  pages={6840--6851},
  year={2020}
}

@inproceedings{karim2023free,
  title={{Free-Editor}: Zero-shot text-driven {3D} scene editing},
  author={Karim, Nazmul and Khalid, Umar and Iqbal, Hasan and Hua, Jing and Chen, Chen},
  booktitle={European Conference on Computer Vision},
  pages={2543--2552},
  year={2024}
}

@article{kim2023collaborative,
  title={Collaborative score distillation for consistent visual editing},
  author={Kim, Subin and Lee, Kyungmin and Choi, June Suk and Jeong, Jongheon and Sohn, Kihyuk and Shin, Jinwoo},
  journal={Advances in Neural Information Processing Systems},
  volume={36},
  pages={73232--73257},
  year={2023}
}

@article{krizhevsky2012imagenet,
  title={Imagenet classification with deep convolutional neural networks},
  author={Krizhevsky, Alex and Sutskever, Ilya and Hinton, Geoffrey E},
  journal={Advances in Neural Information Processing Systems},
  volume={25},
  pages={3232--3257},
  year={2012}
}

@inproceedings{li2025cmd,
  title={{CMD}: Controllable multiview diffusion for {3D} editing and progressive generation},
  author={Li, Peng and Ma, Suizhi and Chen, Jialiang and Liu, Yuan and Zhang, Congyi and Xue, Wei and Luo, Wenhan and Sheffer, Alla and Wang, Wenping and Guo, Yike},
  booktitle={Proceedings of the Special Interest Group on Computer Graphics and Interactive Techniques Conference},
  pages={1--10},
  year={2025}
}

@article{li2025id,
  title={{ID-NeRF}: Indirect diffusion-guided neural radiance fields for generalizable view synthesis},
  author={Li, Yaokun and Wang, Shuaixian and Tan, Guang},
  journal={Expert Systems with Applications},
  volume={266},
  pages={126068},
  year={2025}
}

@inproceedings{long2024wonder3d,
  title={{Wonder3D}: Single image to {3D} using cross-domain diffusion},
  author={Long, Xiaoxiao and Guo, Yuan-Chen and Lin, Cheng and Liu, Yuan and Dou, Zhiyang and Liu, Lingjie and Ma, Yuexin and Zhang, Song-Hai and Habermann, Marc and Theobalt, Christian and others},
  booktitle={Proceedings of the IEEE/CVF Conference on Computer Vision and Pattern Recognition},
  pages={9970--9980},
  year={2024}
}

@article{mildenhall2021nerf,
  title={{NeRF}: Representing scenes as neural radiance fields for view synthesis},
  author={Mildenhall, Ben and Srinivasan, Pratul P and Tancik, Matthew and Barron, Jonathan T and Ramamoorthi, Ravi and Ng, Ren},
  journal={Communications of the ACM},
  volume={65},
  number={1},
  pages={99--106},
  year={2021}
}

@inproceedings{mirzaei2023spin,
  title={{SPIn-NeRF}: Multiview segmentation and perceptual inpainting with neural radiance fields},
  author={Mirzaei, Ashkan and Aumentado-Armstrong, Tristan and Derpanis, Konstantinos G and Kelly, Jonathan and Brubaker, Marcus A and Gilitschenski, Igor and Levinshtein, Alex},
  booktitle={Proceedings of the IEEE/CVF Conference on Computer Vision and Pattern Recognition},
  pages={20669--20679},
  year={2023}
}

@article{mumtaz2023llms,
  title={{LLMs-Healthcare}: Current applications and challenges of large language models in various medical specialties},
  author={Mumtaz, Ummara and Ahmed, Awais and Mumtaz, Summaya},
  journal={Artificial Intelligence in Health},
  volume={1},
  number={2},
  pages={16--28},
  year={2024}
}

@inproceedings{patashnik2024consolidating,
  title={Consolidating attention features for multi-view image editing},
  author={Patashnik, Or and Gal, Rinon and Cohen-Or, Daniel and Zhu, Jun-Yan and De la Torre, Fernando},
  booktitle={SIGGRAPH Asia Conference},
  pages={1--12},
  year={2024}
}

@inproceedings{poole2022dreamfusion,
  title={{DreamFusion}: {Text-to-3D} using {2D} diffusion},
  author={Poole, Ben and Jain, Ajay and Barron, Jonathan T and Mildenhall, Ben},
  booktitle={International Conference on Learning Representations},
  pages={3276--3287},
  year={2023}
}

@inproceedings{rojas2024datenerf,
  title={{DATENeRF}: Depth-aware text-based editing of {NeRF}},
  author={Rojas, Sara and Philip, Julien and Zhang, Kai and Bi, Sai and Luan, Fujun and Ghanem, Bernard and Sunkavall, Kalyan},
  booktitle={European Conference on Computer Vision},
  pages={2276--2287},
  year={2024}
}

@article{shahbazi2024inserf,
  title={{InseRF}: Text-driven generative object insertion in neural {3D} scenes},
  author={Shahbazi, Mohamad and Claessens, Liesbeth and Niemeyer, Michael and Collins, Edo and Tonioni, Alessio and Van Gool, Luc and Tombari, Federico},
  journal={arXiv preprint arXiv:2401.05335},
  year={2024}
}

@inproceedings{szegedy2015going,
  title={Going deeper with convolutions},
  author={Szegedy, Christian and Liu, Wei and Jia, Yangqing and Sermanet, Pierre and Reed, Scott and Anguelov, Dragomir and Erhan, Dumitru and Vanhoucke, Vincent and Rabinovich, Andrew},
  booktitle={Proceedings of the IEEE Conference on Computer Vision and Pattern Recognition},
  pages={1--9},
  year={2015}
}

@article{tian2020joint,
  title={Joint temporal context exploitation and active learning for video segmentation},
  author={Tian, Yan and Cheng, Guohua and Gelernter, Judith and Yu, Shihao and Song, Chao and Yang, Bailin},
  journal={Pattern Recognition},
  volume={100},
  pages={107158},
  year={2020}
}

@article{tian2022dual,
  title={A dual discriminator adversarial learning approach for dental occlusal surface reconstruction},
  author={Tian, Sukun and Huang, Renkai and Li, Zhenyang and Fiorenza, Luca and Dai, Ning and Sun, Yuchun and Ma, Haifeng},
  journal={Journal of Healthcare Engineering},
  volume={2022},
  number={1},
  pages={1933617},
  year={2022}
}

@article{tian2023revised,
  title={A revised approach to orthodontic treatment monitoring from oralscan video},
  author={Tian, Yan and Jian, Guotang and Wang, Jialei and Chen, Hong and Pan, Lei and Xu, Zhaocheng and Li, Jianyuan and Wang, Ruili},
  journal={IEEE Journal of Biomedical and Health Informatics},
  volume={27}, 
  number={12}, 
  pages={5827--5836},
  year={2023}
}

@article{tian2024rgb, 
  title={{RGB} oralscan video-based orthodontic treatment monitoring}, 
  author={Tian, Yan and Fu, Hanshi and Wang, Hao and Liu, Yuqi and Xu, Zhaocheng and Chen, Hong and Li, Jianyuan and Wang, Ruili}, 
  journal={Science China Information Sciences},
  volume={67}, 
  number={1}, 
  pages={112107}, 
  year={2024} 
}

@article{tian2026DM-CFO,
title={{DM-CFO}: A diffusion model for compositional {3D} tooth generation with collision-free optimization},
author={Tian, Yan and Xue, Pengcheng and Ding, Weiping and Hassaballah, Mahmoud and Egiazarian, Karen and Conci, Aura and Sengur, Abdulkadir and Rutkowski, Leszek},
journal={IEEE Transactions on Visualization and Computer Graphics},
volume={32},
number={7},
pages={5470–5482},
year={2026}
}

@article{wang2022tooth,
  title={A tooth surface design method combining semantic guidance, confidence, and structural coherence},
  author={Wang, Peng and Tian, Yan and Liu, Nali and Wang, Jialei and Chai, Shuangming and Wang, Xun and Wang, Ruili},
  journal={IET Computer Vision},
  volume={16},
  number={8},
  pages={727--735},
  year={2022}
}

@inproceedings{wang2024view,
  title={View-consistent {3D} editing with {Gaussian} splatting},
  author={Wang, Yuxuan and Yi, Xuanyu and Wu, Zike and Zhao, Na and Chen, Long and Zhang, Hanwang},
  booktitle={European Conference on Computer Vision},
  pages={404--420},
  year={2024}
}

@article{wang2025diff,
  title={{Diff-OSGN}: Diffusion-based occlusal surface generation network with geometric constraints},
  author={Wang, Chen and Wei, Guangshun and Tsoi, James Kit Hon and Cui, Zhiming and Lu, Shuyi and Liu, Zhenpeng and Zhou, Yuanfeng},
  journal={Computational Visual Media},
  volume={11},
  number={4},
  pages={817--832},
  year={2025}
}

@article{wang2025ie,
  title={{IE-NeRF}: Exploring transient mask inpainting to enhance neural radiance fields in the wild},
  author={Wang, Shuaixian and Xu, Haoran and Li, Yaokun and Chen, Jiwei and Tan, Guang},
  journal={Neurocomputing},
  volume={618},
  pages={129112},
  year={2025}
}

@article{wang2025learning,
  title={Learning hierarchical uncertainty from hybrid representations for neural active reconstruction},
  author={Wang, Shuaixian and Li, Yaokun and Guo, Chenhui and Tan, Guang},
  journal={Pattern Recognition},
  pages={112493},
  year={2025}
}

@inproceedings{warburg2023nerfbusters,
  title={{NeRFBusters}: Removing ghostly artifacts from casually captured {NeRFs}},
  author={Warburg, Frederik and Weber, Ethan and Tancik, Matthew and Holynski, Aleksander and Kanazawa, Angjoo},
  booktitle={Proceedings of the IEEE/CVF International Conference on Computer Vision},
  pages={18120--18130},
  year={2023}
}

@inproceedings{weber2024nerfiller,
  title={{NeRFiller}: Completing scenes via generative {3D} inpainting},
  author={Weber, Ethan and Ho{\l}y{\'n}ski, Aleksander and Jampani, Varun and Saxena, Saurabh and Snavely, Noah and Kar, Abhishek and Kanazawa, Angjoo},
  booktitle={Proceedings of the IEEE/CVF Conference on Computer Vision and Pattern Recognition},
  pages={1669--1679},
  year={2024}
}

@inproceedings{xiang2025structured,
  title={Structured {3D} latents for scalable and versatile {3D} generation},
  author={Xiang, Jianfeng and Lv, Zelong and Xu, Sicheng and Deng, Yu and Wang, Ruicheng and Zhang, Bowen and Chen, Dong and Tong, Xin and Yang, Jiaolong},
  booktitle={IEEE/CVF Conference on Computer Vision and Pattern Recognition},
  pages={21469--21480},
  year={2025}
}

@article{xue2026SVGS,
title={{SVGS}: Single-View to {3D} Object Editing via Gaussian Splatting},
author={Xue, Pengcheng and Tian, Yan and Song, Qiutao and Wang, Ziyi and He, Linyang and Ding, Weiping and Hassaballah, Mahmoud and Egiazarian, Karen and Yang, Wei-fa and Rutkowski, Leszek},
journal={ACM Transactions on Multimedia Computing Communications and Applications},
volume={22},
number={8},
pages={1--19},
year={2026}
}

@article{zhao2026FU-Mamba,
title={FU-Mamba: A frequency-enhanced dynamic scanning framework for oralscan image segmentation},
author={Zhao, Xinxin and Ye, Jinpeng and Wei, Bo and Wu, Liqin and Hassaballah, Mahmoud and Egiazarian, Karen and Conci, Aura and Albuquerque, Victor Hugo C. de and Sengur, Abdulkadir and Rutkowski, Leszek and Tian, Yan},
journal={Neurocomputing},
volume={701},
pages={134618},
year={2026}
}

@article{zhao2026innovative,
title={Innovative tooth segmentation using hierarchical features and bidirectional sequence modeling},
author={Zhao, Xinxin and Jiang, Jian and Tian, Yan and Wu, Liqin and Xu, Zhaocheng and Yang, Wei-fa and Zou, Yunuo and Wang, Xun},
journal={Pattern Recognition},
volume={175},
pages={113045},
year={2026}
}

\end{document}